\pdfoutput=1
\documentclass[letterpaper,10pt,twocolumn]{article}

\usepackage[margin=0.75in,columnsep=0.3in]{geometry}
\usepackage[T1]{fontenc}
\usepackage[utf8]{inputenc}
\usepackage[hyphens]{url}
\usepackage{graphicx}
\usepackage{natbib}
\usepackage{caption}
\usepackage{amsmath}

\usepackage{amssymb}
\usepackage{newtxtext,newtxmath}
\usepackage{soul}
\usepackage{algorithm}
\usepackage{algorithmic}
\usepackage{newfloat}
\usepackage{listings}
\usepackage{booktabs}
\usepackage{array}
\usepackage{xcolor}
\usepackage[colorlinks=true,allcolors=blue!55!black,breaklinks=true]{hyperref}

\setcitestyle{authoryear,round,aysep={},yysep={;},notesep={, }}
\renewcommand{\cite}[1]{\citep{#1}}
\DeclareCaptionStyle{ruled}{labelfont=normalfont,labelsep=colon,strut=off}
\floatstyle{ruled}
\newfloat{listing}{tb}{lst}{}
\floatname{listing}{Listing}

\newcommand{\affmark}[1]{\raisebox{0.55ex}{\footnotesize #1}}
\renewcommand{\textsuperscript}[1]{\affmark{#1}}
\newcommand{\corresponding}{\affmark{$\ast$}}

\makeatletter
\gdef\@affiliations{}
\newcommand{\affiliations}[1]{\gdef\@affiliations{#1}}
\gdef\@contact{}
\newcommand{\contact}[1]{\gdef\@contact{#1}}
\renewcommand{\maketitle}{%
  \twocolumn[%
    \begin{@twocolumnfalse}
      \vspace*{0.15in}
      \begin{center}
        {\LARGE\bfseries\@title\par}
        \vspace{0.20in}
        {\large\@author\par}
        \vspace{0.12in}
        {\small\itshape\@affiliations\par}
      \end{center}
      \vspace{0.22in}
    \end{@twocolumnfalse}
  ]%
  \ifx\@contact\@empty\else
    \footnotetext[1]{Corresponding authors: \@contact}%
  \fi
}
\makeatother

\newenvironment{links}{%
  \begingroup\small\par\vspace{0.4em}%
  \newcommand{\link}[2]{\par\noindent\textbf{##1} --- \url{##2}}%
}{\par\vspace{0.4em}\endgroup}

\renewenvironment{abstract}{%
  \centerline{\bfseries Abstract}\vspace{0.5ex}%
  \begin{quote}\small%
}{\par\end{quote}}

\title{Likelihood Is Not Sample Quality: Correcting Generative Model Scores for Local Entropy Across Text, Images and Proteins}

\author{
    Francesco Calvanese\textsuperscript{\rm 1,\rm 2}\corresponding,
    Jorge Fernandez-de-Cossio-Diaz\textsuperscript{\rm 1}\corresponding,
    Lorenzo Rosset\textsuperscript{\rm 3,\rm 2},\\
    Martin Weigt\textsuperscript{\rm 2,\rm 4},
    Francesco Zamponi\textsuperscript{\rm 5}
}
\affiliations{
    \textsuperscript{\rm 1}Institut de Physique Th\'eorique, Universit\'e Paris-Saclay, CNRS, CEA, Gif-sur-Yvette, France\\
    \textsuperscript{\rm 2}Sorbonne Universit\'e, CNRS, Dept.\ of Computational, Quantitative and Synthetic Biology -- CQSB, Paris, France\\
    \textsuperscript{\rm 3}\'Ecole Normale Sup\'erieure, CNRS, Laboratoire de Physique -- LPENS, Paris, France\\
    \textsuperscript{\rm 4}Institut Universitaire de France (IUF), France\\
    \textsuperscript{\rm 5}Dipartimento di Fisica, Sapienza Universit\`a di Roma, Rome, Italy
}
\contact{calvanesefranc@gmail.com, jorge.fdcd@ipht.fr}

\begin{document}

\maketitle

\begin{abstract}
Generative-model likelihood is often implicitly interpreted as a global measure of sample quality. Yet, a puzzling observation is that equally valid samples from different regions of a data distribution often have systematically different likelihoods, breaking the correspondence between likelihood and quality. We show that this is generally expected whenever data-space regions carrying comparable probability mass have different accessible volumes. Raw likelihood therefore conflates sample quality with local multiplicity of plausible states. Framing this phenomenon in a statistical physics perspective, we propose an entropy-corrected likelihood score, which is naturally interpretable as a local, pointwise free-energy. We show that this score improves the selection of high-quality samples, in energy-based, autoregressive, and diffusion models, across images, text and protein datasets, whereas likelihood-based ranking prefers samples in low-entropy regions, regardless of their quality. In all cases, valid samples fall along an approximately linear energy--entropy band. Our work thus provides a simple, broadly applicable and interpretable approach to the difference between sample quality and likelihood in generative models.
\end{abstract}

\begin{links}
\link{Code}{https://github.com/FrancescoCalvanese/likelihood-is-not-sample-quality}
\link{Datasets}{https://doi.org/10.5281/zenodo.24792854}
\end{links}

\section{Introduction}

Generative models learn a probability distribution $p_\theta$ (where $\theta$ denotes the parameters learned by the model) over a complex high-dimensional data space. Sampling from $p_\theta$ then produces new objects that are similar to
members of the training set: proteins with measurable activity, realistic images, fluent text, and working code. In statistical-physics terms, a model energy can be defined as the negative log-likelihood
\begin{equation}
E(x) = -\log p_\theta(x),
\end{equation}
that will be measured in $nats$ throughout the paper. The standard intuition is then simple:
better states should have lower energy, and worse states higher energy.

Although this intuition supports using the likelihood as a quality score, it breaks down because valid data are not energetically homogeneous. In MNIST~\cite{mnist}, images of the digit 1 receive systematically lower energy than other equally valid digits (see Figs.~\ref{fig:fig1} and~\ref{fig:mnist}C)~\cite{zhang2023persistently,izmailov2020semi}. As a result, lowering the model temperature or filtering samples by raw likelihood does not just select better digits; it preferentially selects a digit class over the others.
Likewise, diffusion models trained on CIFAR-10~\cite{cifar} assign higher likelihood to low-complexity images.

Another example is provided by generative models of protein sequences.
Natural variants, all expected to be functional, often span hundreds of $nats$ and different ortholog groups occupy distinct energy bands \cite{Schmelkin2026}.
These models are often used to predict the impact of single-residue mutations~\cite{protein}:
mutations that increase energy are more often deleterious.
Yet the scale of these local effects is small compared with the global energetic landscape of natural sequences. A single mutation may shift the energy by only a few
$nats$, while two valid homologous sequences
may differ by hundreds. Energy can therefore be locally informative while remaining globally misleading.

In images and text, generative models have been observed to assign low energy (high likelihood) to visually or semantically corrupted states~\cite{ood}. Such states are rarely produced by ordinary sampling, yet their energies still overlap with those of valid data. Low energy alone does not certify that a sample is natural, functional, or semantically valid. As a result, raw likelihood can be unreliable for out-of-distribution (OOD) detection. Many corrections have been proposed to address this problem, including likelihood ratios~\cite{ren2019likelihood}, input-complexity
corrections~\cite{serra2020input}, and density-of-states
methods~\cite{morningstar2021density}. These approaches differ in their technical details but share a common goal: correcting raw likelihood for the structure of the region in which a sample lies.

In this paper, we propose a general interpretation of these phenomena. We argue that likelihood failures as a quality score arise naturally when a generative model is asked to represent data with heterogeneous variability. We show that, across different model architectures and datasets, generative models are better understood not as defining a single global quality score through $E(x)$, but as learning a linear energy--entropy band across valid data (Fig.~\ref{fig:mnist}C; Fig.~\ref{fig:quality}A,D; Fig.~\ref{fig:tinyllama}A; and Fig.~\ref{fig:protein}). Low-entropy regions occupy the lower-energy part of the band, whereas more variable, high-entropy regions occur at higher energies. Valid samples therefore do not simply lie below a global energy threshold; their energy must be evaluated relative to the value expected at their local entropy.

We make this idea operational by introducing a pointwise free energy that
quantifies the energy–entropy tradeoff at the level of individual samples. The correction is deliberately simple and interpretable, yet it already explains much of the improvement obtained by existing likelihood corrections. We test this interpretation across energy-based, autoregressive, and diffusion models, and across images, text, and protein datasets.

\paragraph{Positioning.} The failures of likelihood as a quality score, and their remedies, have been studied separately in several fields. In out-of-distribution detection, likelihood has been corrected for input complexity~\cite{serra2020input,pmlr-v163-caterini22a} and for the local intrinsic dimension of the data~\cite{pmlr-v235-kamkari24a}. In language generation, locally typical sampling compares the surprisal of each token with the entropy of its predictive distribution~\cite{meister2023locally}. In protein modeling, mutations are commonly scored by their energy relative to the wild type~\cite{hopf2017mutation}. The contribution of this paper is a unifying statistical-physics interpretation of these fixes, which can be read as estimates of the local entropy of a sample or of the reference energy of the region in which it lies. Building on this view, we propose a simple local free-energy score that satisfies natural quality requirements and is, in spirit, the common form of these domain-specific corrections.

\section{Methods}
\label{sec:methods}

\begin{figure}[tb]
\centering
\includegraphics[width=\columnwidth]{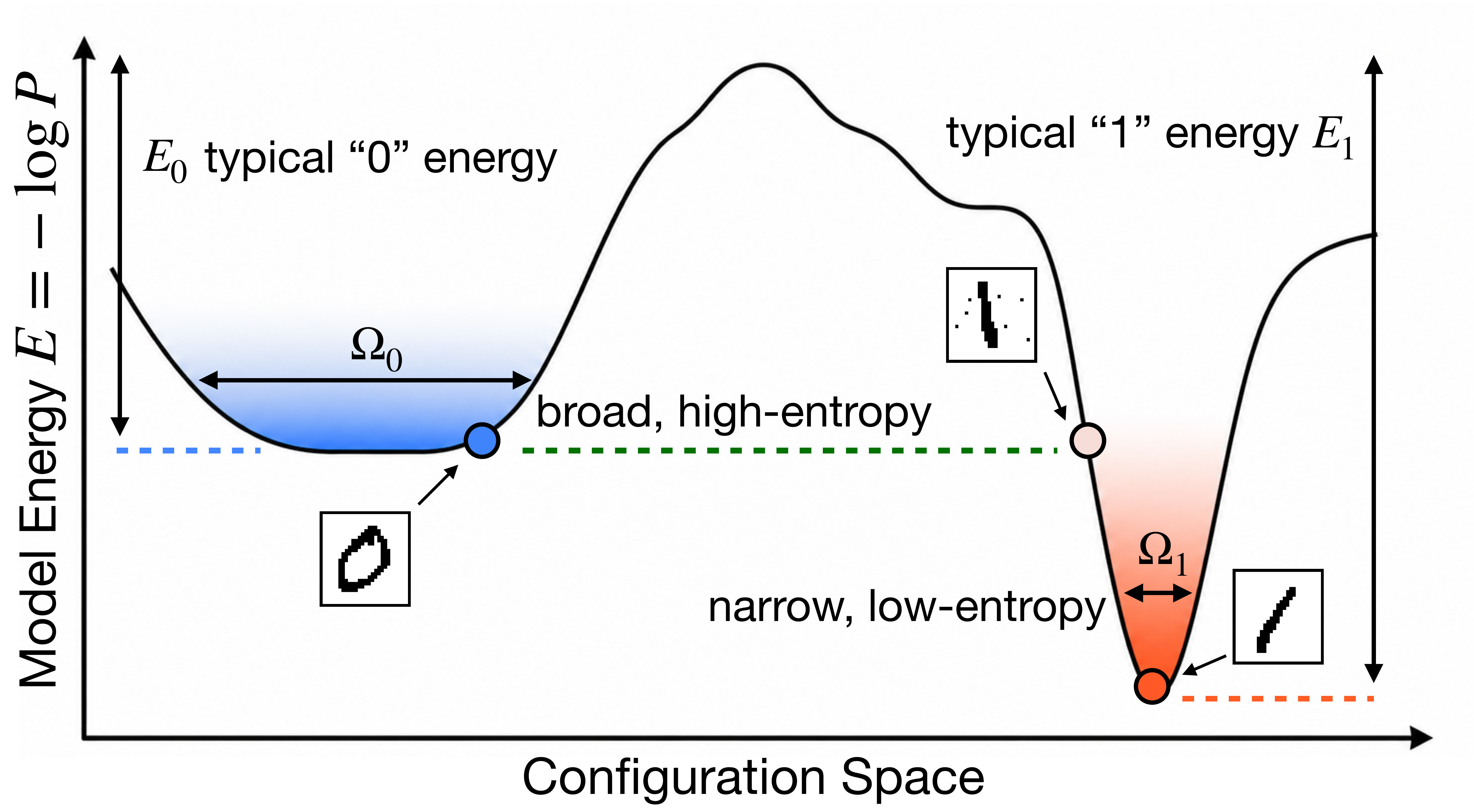}
\caption{For two equally frequent macrostates, the broad, high-entropy
digit ``0'' region has higher typical model energy than the narrow,
low-entropy digit ``1'' region, keeping their total probability masses
comparable.}
\label{fig:fig1}
\end{figure}

\paragraph{The energy--entropy band.}
In statistical physics, a region of data-space $\mathcal{M}_k$ is called a \emph{macrostate}. Its volume $\Omega_k$ counts the number of points within $\mathcal{M}_k$, more conveniently measured in terms of the entropy $S_k=\log\Omega_k$.
It may represent a digit class, a set of protein orthologs, an image category,
or a group of related texts.
As illustrated in Fig.~\ref{fig:fig1}, different macrostates can have very different sizes. Valid ``1'' images in MNIST are relatively constrained
while 0's vary in width, curvature, stroke thickness, and inclination; hence
the ``0'' macrostate is more \emph{entropic}:
$\Omega_0 \gg \Omega_1$.

If states in $\mathcal{M}_k$ have typical energy $E_k$, the total probability mass of the macrostate scales as $p_\theta(\mathcal{M}_k)\propto\Omega_k e^{-E_k}$. If $\pi_k$ is the target frequency of macrostate $k$ in the data, a well-trained model should satisfy
$p_\theta(\mathcal{M}_k)\approx\pi_k$. Taking logarithms gives the relation
\begin{equation}
E_k-S_k=-\log\pi_k+\text{const.}
\label{eq:band}
\end{equation}
Digit classes in MNIST are balanced, $\pi_k=\text{const.}$, so $E_k-S_k$ is constant across macrostates. The broader ``0'' macrostate consequently has higher typical energy than the
narrower ``1'' macrostate, not because zeros are worse digits, but because their
probability mass is spread over more configurations.

In real datasets the macrostates need not be balanced. We discuss the effect of unbalanced frequencies in Appendix~\ref{app:freeenergy}, and show that it has little impact on the corrected score (Appendix~\ref{app:gmm}). For balanced macrostates, Eq.~\eqref{eq:band} implies that valid data lie along a linear \emph{energy--entropy band}.
High-entropy macrostates lie higher on the band and low-entropy ones lower. An energy difference between valid states may reflect accessible volume rather
than quality.

This macrostate description is only a conceptual device: real data regions may overlap and may not have sharp boundaries. Its purpose is to make the origin of
the energy--entropy band explicit. In practice, the methods introduced in this work do not require
these regions to be identified or sharply separated.

\paragraph{Free energy as a measure of quality.}
\label{sec:quality}

The previous section reveals why raw energy cannot serve as a quality
score for entropically heterogeneous datasets.
A meaningful score should compare a point to the typical energy scale of its own region. To make this intuition precise, we model the training data as a two-step process: a macrostate $\mathcal{M}_k$ is drawn with probability $\pi_k$, and a sample is then
drawn from the within-macrostate distribution
\begin{equation}
q_k(x) = p(x \mid \mathcal{M}_k),
\quad\text{so that}\quad
p(x)= \sum_k \pi_k q_k(x).
\end{equation}
We require a quality score to satisfy two properties:
\begin{enumerate}
  \item \emph{Intra-macrostate consistency.} Within a macrostate,
  lower-energy samples remain higher quality.
  \item \emph{Macrostates stay globally comparable.} Training samples from different macrostates are centered on the same score, so that no macrostate is favored through its entropy alone.
\end{enumerate}
A score satisfying both requirements is
\begin{equation}
F(x) = E(x) - E_{\mathcal{M}(x)},
\label{eq:qrel}
\end{equation}
where $\mathcal{M}(x)$ is the macrostate containing $x$, and
\begin{equation}
E_{k}
=
\mathbb{E}_{x\sim q_k}
\!\left[
E(x)
\right]
\label{eq:eref}
\end{equation}
is the expected energy over samples from $\mathcal{M}_k$.

This decomposition separates two scales. The energy--entropy band describes the
\emph{between-macrostate baseline}: different macrostates have different typical
energy scales because they have different entropies. The corrected score keeps
the \emph{within-macrostate residual},
namely the part of the energy left after subtracting the local baseline. Thus the
band does not assume that all samples inside a macrostate have the same energy.
It only describes how the mean energy scale shifts from one region to another.
The free-energy score then ranks deviations around that local scale. Raw energy
therefore mixes a global entropy-dependent component with a local
quality-dependent component; the correction removes the former while preserving
the latter.

The reference energy is indeed tied to the entropy of the corresponding
within-macrostate distribution. In the idealized case where the model matches the
data distribution and the macrostates do not overlap,
\[
p_\theta(x)
=
\pi_k q_k(x)
\qquad
\text{for } x\in\mathcal{M}_k,
\]
we have
\begin{align}
E_{k}
=
\mathbb{E}_{x\sim q_k}
\!\left[
-\log p_\theta(x)
\right]
=
H(q_k) - \log \pi_k .
\label{eq:eref-entropy}
\end{align}
where $H(q_k)$ is the entropy of $q_k$.
For balanced data,
\begin{equation}
E_{k} = H(q_k) + \mathrm{const}.
\label{eq:eref-balanced}
\end{equation}
Substituting this into~\eqref{eq:qrel} gives, up to a constant,
\begin{equation}
F(x)
=
E(x)
-
H\!\big(q_{\mathcal{M}(x)}\big).
\label{eq:qrel-entropy}
\end{equation}
Quality is therefore measured by an energy--entropy tradeoff.
This score has an immediate statistical-physics reading: it is an energy minus an
entropy, i.e.\ a free-energy-like quantity. In a physical system, distinct
macrostates can coexist only when the imposed conditions make their free energies
equal. Here, likewise, regions of widely varying entropy can be sampled together
because the balance condition enforces an analogous free-energy equality.

In practice, we do not have access to the macrostates, so the reference energy
$E_{k}$, and in particular the entropy $H(q_k)$, cannot
be computed directly. We therefore replace the exact baseline by a pointwise
local-entropy proxy
\[
H\!\big(q_{\mathcal{M}(x)}\big)
\approx
\lambda S_{\mathrm{loc}}(x)
\]
and compute the operational score
\begin{equation}
F(x)
=
E(x)
-
\lambda S_{\mathrm{loc}}(x),
\label{eq:qs}
\end{equation}
where $\lambda$ calibrates the scale of the entropy proxy and is fitted so that $F(x)$ is as constant as possible over the training set. It must be noted that, since $\lambda$ is a least-squares slope, the spread of $F$ is reduced with respect to that of $E$ by a factor $\approx\sqrt{1-r^2}$, with $r$ the Pearson correlation of $E$ and $S_{\mathrm{loc}}$. The interesting part is that the residual variation acts as a meaningful quality metric. For a good $S_{\mathrm{loc}}$ proxy, a unit slope $\lambda=1$ is expected without fitting; fitting is required because we use proxies (see the TinyLlama experiment in the Results and Appendix~\ref{app:text-ancestral}).
Equation~\eqref{eq:qs} is the operational surrogate for~\eqref{eq:qrel}. As we will see below,
there are several possible local-entropy proxies that estimate the viable volume around a point. Because these proxies depend only on $x$, the score can be computed without explicitly identifying the macrostates.

\paragraph{Sensitivity to corrupted data.}
\label{par:corrupted-sensitivity}
Due to the presence of the global macrostate entropy term, corrupted data points near narrow low-entropy data regions can inherit low energies, comparable to true data, as illustrated in Fig.~\ref{fig:fig1}, making raw energy unreliable for OOD detection. Since the free-energy score in Eq.~\eqref{eq:qs} cancels the entropic contribution, a corruption can remain detectable by its displacement from the energy--entropy band, even when its raw energy remains within the range of valid data.

It is natural to ask why maximum-likelihood training does not push the energy of corrupted states outside the training-data range. Regularization and pseudocounts already limit this separation by preventing the energy from varying too sharply around a given state. We show that, even in their
absence, the additional penalty accumulated along the corrupted direction grows only logarithmically with training time (Appendix~\ref{app:scaling}). Consequently, gaining an additional energy margin requires exponentially more
training, potentially pushing the model into an overfitting regime. We derive this scaling theoretically for a pairwise spin model
(Appendix~\ref{app:scaling-theory}). Building on logarithmic
max-margin asymptotics for separable models~\cite{soudry2018implicit},
we further generalize the result to finite exponential-family models
with multiple nonnegative features absent from the training data
(Appendix~\ref{app:exponential}). We verify the prediction empirically
in a fully connected pairwise model
(Appendix~\ref{app:scaling-numerics}) and the MNIST
RBM (Appendix~\ref{app:scaling-empirical}).

\paragraph{Temperature and mode collapse.}
\label{sec:temperature}
A commonly observed phenomenon in generative models is that likelihood filtering
or sampling at lower temperature, intended to select high-likelihood samples, often leads to mode collapse~\cite{holtzman2020curious}. In MNIST, low-temperature samples concentrate on the digit ``1''. In CIFAR-like image models, likelihood filtering selects low-complexity images, such as airplanes and ships with uniform backgrounds. These effects arise naturally from the energy--entropy interpretation developed above. The derivation of the energy--entropy band assumed that the training distribution
maintains a balanced representation of its macrostates. In statistical-physics terms, the population of macrostate $k$ is controlled by its free energy,
\begin{equation}
\begin{aligned}
\pi_k(T)\propto e^{-F_k(T)/T},\quad
F_k(T)=E_k - T S_k,
\end{aligned}
\label{eq:pop-law}
\end{equation}
where $S_k$ is the macrostate entropy.
As $T$ decreases,
low-energy macrostates become exponentially favored over entropically favored macrostates. As $T\to0$, macrostates with lowest energy dominate.
Mode collapse therefore emerges as a direct consequence of changing the energy--entropy tradeoff. The same mechanism that produces the energy--entropy band at the training temperature predicts how probability mass redistributes when temperature is lowered.

\section{Results}
\label{sec:experiments}

We evaluate the energy--entropy likelihood interpretation on four generative models trained on different
datasets: a restricted Boltzmann machine (RBM) trained on MNIST, a denoising
diffusion probabilistic model (DDPM) trained on CIFAR-10, an autoregressive
transformer LLM on text (TinyLlama), and a direct-coupling-analysis (DCA) model trained on
the beta-lactamase protein family.

We define a model energy $E(x)$ and a local-entropy $S_{\mathrm{loc}}(x)$, or adequate proxies when the exact quantities are not available; see Table~\ref{tab:band-stats} and Appendix~\ref{app:model-details}.
The coefficient
$\lambda$ is fitted regressing $E$ against $S_{\mathrm{loc}}$ over the data:
training data for MNIST, CIFAR-10, and beta-lactamase, and uncorrupted generated continuations for TinyLlama.
We then define the operational free energy
as in Eq.~\eqref{eq:qs}.
Corruption-detection performance is reported in Table~\ref{tab:corruption-auroc}.

\begin{figure*}[t]
    \centering
    \includegraphics[width=\textwidth]{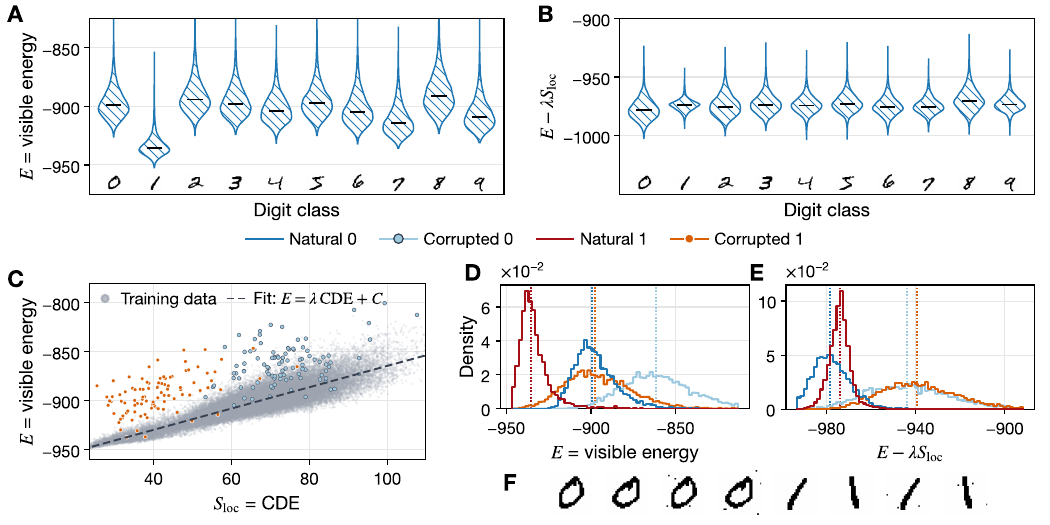}
    \caption{RBM on MNIST.
    \textbf{(A,B)} Class-conditional distributions of the visible energy $E$
    and corrected score $F=E-\lambda S_{\mathrm{loc}}$, with
    $S_{\mathrm{loc}}$ estimated by CDE.
    \textbf{(C)} Training data define a fitted energy--entropy band; sparse
    pixel corruptions of zeros and ones deviate from it.
    \textbf{(D,E)} Distributions of $E$ and $F$ for natural and corrupted
    digits; dotted lines mark the means.
    \textbf{(F)} Representative natural digits and their corrupted
    counterparts.}
    \label{fig:mnist}
\end{figure*}

\begin{figure*}[t]
    \centering
    \includegraphics[width=\textwidth]{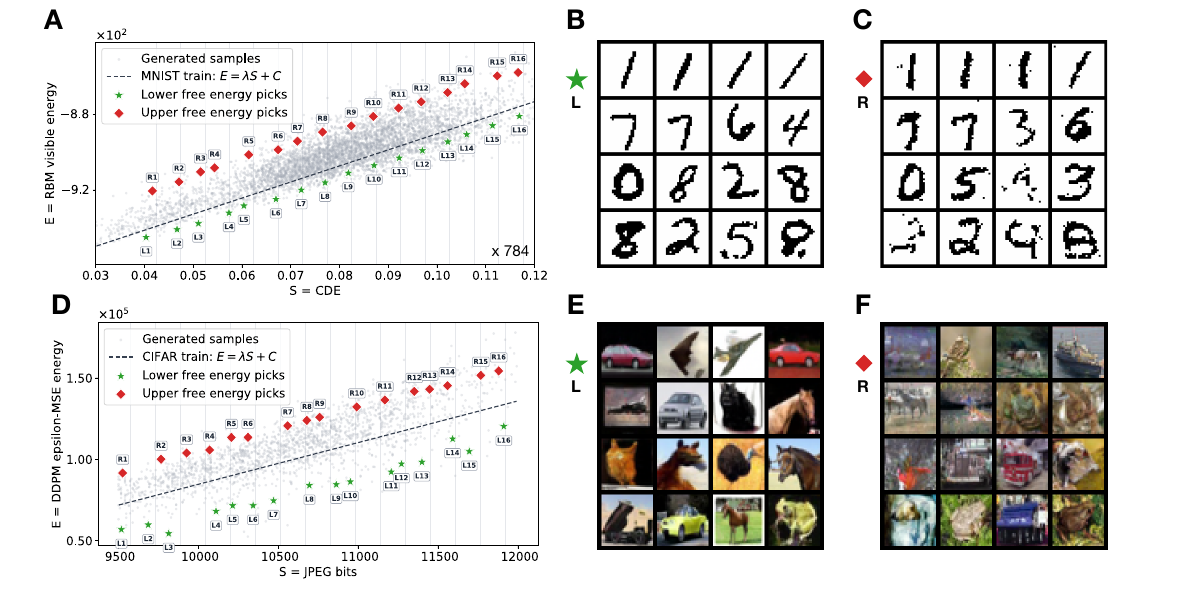}
    \caption{Sample quality at matched local entropy for MNIST
    (A--C) and CIFAR-10 (D--F).
    \textbf{(A,D)} Generated samples in the $(S_{\mathrm{loc}},E)$ plane;
    dashed lines show the training bands, and markers select lower- and
    upper-$F$ samples within entropy bins.
    \textbf{(B,E)} Lower-$F$ samples.
    \textbf{(C,F)} Upper-$F$ samples.}
    \label{fig:quality}
\end{figure*}

\paragraph{Restricted Boltzmann Machine on MNIST:}
Digit labels in MNIST give a clear macrostate decomposition into balanced, visually distinct classes with different levels of structural
variability. The quality of generated samples can be assessed directly by visual inspection.

We train an RBM on a binarized version of MNIST, obtaining the model energy exactly by marginalizing over the hidden variables. As a local-entropy proxy we use the context-dependent entropy (CDE)~\cite{vigue2022deciphering}, the sum over pixels of the conditional entropy of each pixel given all the others (Appendix~\ref{app:rbm}).
As predicted, the training data form an approximately linear band in the plane defined by the visible-state energy $E$ and the local-entropy proxy $S_{\mathrm{loc}}$ (Fig.~\ref{fig:mnist}), with
Pearson correlation $r=0.90$ and fitted slope $\lambda=1.09$
(Table~\ref{tab:band-stats}).

The energy distribution varies substantially across digit classes. In
particular, the digit ``1'' lies predominantly in the low-energy portion of the
distribution (Fig.~\ref{fig:mnist}A). This behavior is consistent with the
energy--entropy interpretation: ``1'' images are structurally constrained and
occupy a smaller region of image space, whereas digits with greater variability
in shape, curvature, thickness, and orientation span broader, higher-entropy
regions.

Subtracting the fitted $S_\mathrm{loc}$ substantially reduces this class dependence. The per-class distributions of $F$ are centered within a narrower common range (Fig.~\ref{fig:mnist}B), in agreement with the comparable macrostates condition. Across the complete reference set, the interdecile range decreases from $46.65$ for $E$ to $19.16$ for $F$ (Table~\ref{tab:band-stats}). Digit identity therefore remains strongly reflected in raw energy but is considerably less informative about the entropy-corrected score.

To test whether the local free energy acts as a quality score, we generate a
set of digits, divide them into bins of $S_{\mathrm{loc}}$, and compare the
lowest- and highest-$F$ samples within each bin. Across increasing but locally
matched values of $S_{\mathrm{loc}}$, low-$F$ samples are generally clean and
recognizable, whereas high-$F$ samples of comparable entropy are noisy,
fragmented, or ambiguous (Fig.~\ref{fig:quality}). Because the samples are matched
in $S_{\mathrm{loc}}$, this quality difference cannot be explained by one group
simply containing less complex digits. Instead, $F$ measures whether a sample
has an unusually high or low energy relative to the local baseline associated
with its entropy.

An analogous analysis performed at matched energy is reported in
Appendix~\ref{app:energy_control}. Together, the two controls show that the observed
quality ordering cannot be attributed to either the energy or entropy term
alone, but instead arises from their relative combination in $F$.

The class-dependent energy shift also determines what happens when the sampling
distribution is sharpened. As the RBM temperature is lowered, generation
concentrates increasingly on the digit ``1'', the class with the lowest
characteristic energy and entropy. Representative generations at $T=0.5$ are reported in
Appendix~\ref{app:mnist-lowT}. Likelihood sharpening therefore preferentially
selects low-entropy classes while discarding equally valid but more entropic
states. The resulting concentration is a predictable consequence of the
energy--entropy tradeoff rather than necessarily a failure of model training.

We next test whether free energy can identify corrupted samples that remain
within the raw-energy range of the training data.
Starting from natural instances of
the digits ``0'' and ``1'', we independently flip each pixel over the complete
$28\times28$ grid with probability $p=0.0065$.
This procedure introduces sparse local defects and can activate pixels that are
absent or highly unlikely in the corresponding natural configurations (Fig.~\ref{fig:mnist}F).
These perturbations generally increase the RBM energy, but the raw-energy
distributions of natural and corrupted samples still overlap for both the
low-entropy digit ``1'' and the higher-entropy digit ``0''
(Fig.~\ref{fig:mnist}D). In particular, a corrupted low-energy digit can retain
lower energy than valid examples drawn from more structurally variable classes.
Raw energy therefore fails to provide a common threshold separating natural and
corrupted samples across macrostates. By contrast, the entropy correction measures each corruption
relative to the local energy baseline. The corrupted samples
are displaced more clearly from the natural distribution in
$F$, even when they remain inside its global raw-energy range
(Fig.~\ref{fig:mnist}E). For corruptions of the low-energy digit ``1'',
the AUROC increases from $0.60$ using $E$ to $0.98$ using
$F$. For digit ``0'', the corresponding increase is smaller,
from $0.94$ to $0.95$. Restricting the natural reference set
to samples at comparable $S_{\mathrm{loc}}$ gives AUROCs of
$0.99$ and $0.96$, respectively
(Table~\ref{tab:corruption-auroc}).
For comparison, we also evaluate the fast likelihood-ratio (LLR) score~\cite{ren2019likelihood} $E-E_{\mathrm{bg}}$, using an independent-pixel background model fitted to the same MNIST training set as the RBM.

The sensitivity-to-corruption analysis predicts that the energy penalty on an unseen corruption grows logarithmically in the number of training iterations (Appendix~\ref{app:scaling}). We test this by tracking the penalty for a fixed set of natural samples and their corrupted neighbors throughout RBM training, and find the predicted logarithmic growth (Appendix~\ref{app:scaling-empirical}). Consequently, obtaining a separation of $\Delta$ nats requires a number of
training iterations that scales exponentially with $\Delta$. For this reason pushing corrupted states beyond the entire
raw-energy range of natural data requires exponentially more
training, whereas their displacement from the narrower local band can reveal
them much earlier.

\paragraph{Diffusion Model on CIFAR-10:} We next use a pretrained DDPM on the CIFAR-10 image dataset. Some models, such as DDPM~\cite{ho2020denoising}, have an intractable likelihood. Thus this experiment tests whether the same interpretation remains useful when both energy and entropy must be replaced by approximate proxies.
Here we use the $\varepsilon$-prediction MSE evaluated on each image as an energy proxy, see Appendix~\ref{app:ddpm}.
This quantity measures the model's denoising loss on individual images,
analogously to how the negative log-likelihood evaluates the training objective
of a likelihood-based model on an individual datapoint.

As a proxy for $S_{\mathrm{loc}}$, we use the JPEG-compressed size of each image.
Compressed size provides a simple measure of image complexity: images with
uniform backgrounds and regular structure are more compressible than images containing heterogeneous textures and fine-scale details. This choice is also consistent with previous work using lossless or lossy compression to estimate input complexity in image likelihood analyses~\cite{serra2020input}. With this proxy, Eq.~\eqref{eq:qs} is essentially the input-complexity score of \citet{serra2020input}, with a fitted coefficient.

Despite the approximate nature of both quantities, the
CIFAR-10 training images again occupy an extended energy--
entropy band (Fig.~\ref{fig:cifar-band}), with Pearson correlation $r=0.86$
and fitted slope $\lambda=25.50$
(Table~\ref{tab:band-stats}). The relation is noisier than
for MNIST, but its persistence indicates that the band is not
restricted to models for which an explicit likelihood can be evaluated.

The class-dependent distortion observed in MNIST also has an analogue in
CIFAR-10. The lowest-energy images are dominated by airplanes and ships against
comparatively uniform backgrounds (Appendix~\ref{app:cifar-band}). These images occupy a relatively simple
and highly compressible region of image space, much as the digit ``1'' does in
MNIST. The raw energy proxy therefore favors a particular combination of
semantic class and background complexity rather than ordering images solely by
visual quality.
Subtracting $\lambda S_{\mathrm{loc}}$ reduces this class dependence, narrowing
the span of the class-conditional score distributions and reducing their
relative shifts (Appendix~\ref{app:cifar-band}). The correction is less
complete than for MNIST, as expected from the overlap between CIFAR-10
categories and the approximate nature of both the denoising-error and JPEG
proxies. Nevertheless, the direction of the effect is consistent: categories
characterized by simpler backgrounds and smaller compressed size lose part of
their systematic raw-energy advantage.
Across the complete CIFAR-10 reference set, the correction
reduces the score interdecile range from $66{,}336$ to
$31{,}275$ in the native units of the DDPM energy proxy
(Table~\ref{tab:band-stats}).
Importantly, as in MNIST, the free-energy score appears to correlate visually
with sample quality. We divide generated images into bins of JPEG-compressed
size and compare the lowest- and highest-$F$ samples within each bin. At
comparable levels of image complexity, low-$F$ samples are generally sharper and
more semantically coherent, whereas high-$F$ samples exhibit distorted objects,
inconsistent textures, or poorly resolved shapes
(Fig.~\ref{fig:quality}). Thus, even when both the energy and entropy coordinates
are approximate, the position of a sample relative to the empirical band remains informative about its visual quality. The complementary matched-energy control, conducted as in the MNIST analysis, produces the same quality ordering (Appendix~\ref{app:energy_control}), supporting the dependence of the result on
the combined free-energy score.
Appendix~\ref{app:svhn} reports how the same scores behave on the standard CIFAR-10 versus SVHN likelihood benchmark: $F$ outperforms $E$ (AUROC $0.88$ vs.\ $0.10$), although the scope of this result is limited, because both are beaten by visual complexity alone (compressed size, $0.96$).

\begin{figure}[t]
    \centering
    \includegraphics[width=\columnwidth]{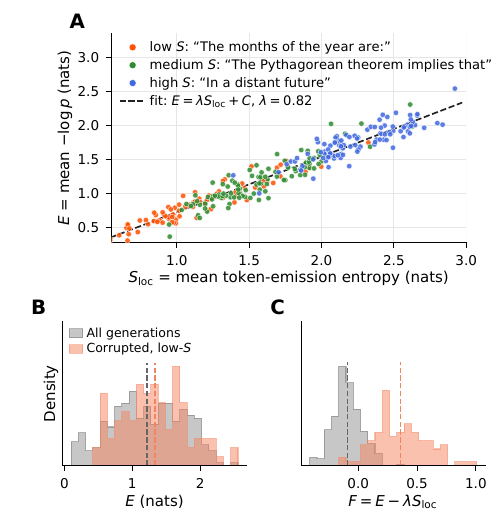}
    \caption{TinyLlama on text.
    \textbf{(A)} Generated continuations from low-, intermediate-, and
    high-entropy prompts define a shared energy--entropy band, with energy
    $E$ given by the $-\log p$ per token, and
    $S_{\mathrm{loc}}$ by the mean token-emission entropy.
    \textbf{(B,C)} Distributions of $E$ and
    $F=E-\lambda S_{\mathrm{loc}}$ for uncorrupted continuations (all prompts) and
    continuations corrupted by swapping two words (on low $S$ prompt); dashed lines mark the
    means.}
    \label{fig:tinyllama}
\end{figure}

\paragraph{TinyLlama Language Model:} LLMs provide a more challenging test, because they
are typically conditioned on user prompts
and the resulting data do not admit a simple decomposition into balanced,
sharply defined classes. We use the 1.1B-parameter TinyLlama model
\cite{zhang2024tinyllama} (Appendix~\ref{app:llm}) and consider three prompt regimes designed to induce
different levels of response variability: a low-entropy factual prompt
(``\texttt{The months of the year are:}''), an intermediate-entropy prompt
(``\texttt{The Pythagorean theorem implies that}''), and a high-entropy open-ended prompt
(``\texttt{In a distant future}'').
For a generated continuation, $E$ is the mean per-token surprisal
$-\log p(a_i\mid a_{<i})$ and $S_{\mathrm{loc}}$ the mean entropy of the
next-token distribution $p(\cdot\mid a_{<i})$, both averaged over the tokens
of the continuation (Appendix~\ref{app:llm}). Continuations are sampled at temperature $1$ with top-$k=50$ and top-$p=0.95$ truncation (Appendix~\ref{app:llm}).

Despite the substantial differences between prompt regimes,
the generated continuations organize around a shared
energy--entropy band (Fig.~\ref{fig:tinyllama}), with Pearson correlation
$r=0.97$ and fitted slope $\lambda=0.82$
(Table~\ref{tab:band-stats}). Responses to the factual prompt tend to have both
lower token surprisal and lower emission entropy, whereas responses to the
open-ended prompt occupy higher-energy and higher-entropy regions of the same
band. The intermediate prompt lies between these two regimes. This separation along a common relation shows how the energy
baseline adapts to the number of locally plausible continuations:
more open-ended prompts produce a broader set of acceptable
responses and therefore support higher token-level entropy
without necessarily producing lower-quality text. When the uncorrupted continuations from all three prompt
regimes are considered together, the entropy correction reduces
the interdecile range from $1.38$ for $E$ to $0.29$ for $F$
(Table~\ref{tab:band-stats}). Thus, the reduction in the pooled
score spread is consistent with the correction removing much
of the systematic offset between the low-, medium-, and
high-entropy prompt regimes.

In Appendix~\ref{app:text-ancestral} we inspect what happens under untruncated ancestral sampling ($T=1$, top-$p=1$). If the $S_{\mathrm{loc}}$ proxy is good and in the same units as $E$, and the sampling is not modified from the standard $T=1$ one, the band naturally has slope $\lambda=1$. Text is the most natural case to test, because it has the cleanest macrostate definition (the prompt) and $S_{\mathrm{loc}}$ is directly the emission entropy. Across 60 prompts, the band then holds with $\lambda=1$ without fitting (prompt means on $E=S_{\mathrm{loc}}$, slope $1.01$).

We next test whether displacement from the band is informative about corrupted
text. Starting from generated continuations, we construct corrupted versions by swapping two words within each response. This perturbation preserves the
sequence length and word content while disrupting local syntax or semantic
coherence. The resulting continuations often remain within the broad raw-energy
range occupied by unperturbed generations. This overlap is especially
pronounced for responses generated from the low-entropy prompt, because their
initial raw-energy advantage can compensate for the relatively small energy
penalty introduced by the corruption.
For comparison, we also evaluate the fast LLR score~\cite{ren2019likelihood} $E-E_{\mathrm{bg}}$, using a unigram (word-frequency) background model estimated from TinyLlama's training data.

The benefit of the correction depends on the prompt regime.
For the low-entropy prompt, the corruption-detection AUROC
increases from $0.55$ using $E$ to $0.97$ using $F$. For the
medium-entropy prompt, it increases from $0.80$ to $0.96$.
For the high-entropy prompt, raw energy is already nearly
perfect, and the AUROC decreases slightly from $0.98$ to
$0.96$. Using an $S_{\mathrm{loc}}$-matched natural reference
set gives $F$ AUROCs of $0.98$, $0.96$, and $0.96$ for the
low-, medium-, and high-entropy prompts, respectively
(Table~\ref{tab:corruption-auroc}).
The correction therefore removes much of the initial
raw-energy advantage of predictable prompt regimes and
places responses generated under different levels of
conditional uncertainty on a more comparable scale. It does
not, however, improve corruption detection in the
high-entropy regime, where raw energy already provides
almost complete separation. Locally typical scoring~\cite{meister2023locally} improves on $E$ less than $F$ for the low- and medium-entropy prompts ($0.66$, $0.90$) and is best for the high-entropy one ($0.99$; Table~\ref{tab:corruption-auroc}).

\begin{figure}[t]
    \centering
    \includegraphics[width=\columnwidth]{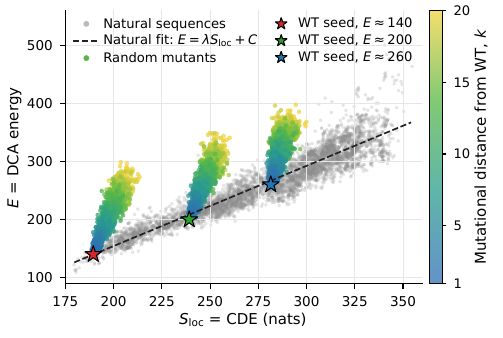}
    \caption{DCA on beta-lactamases.
    Natural sequences define an energy--entropy band in the plane of
    DCA energy $E$ and local entropy $S_{\mathrm{loc}}$, estimated by CDE.
    Stars mark three wild-type (WT) seeds from low-, intermediate-, and
    high-energy regions.
    Colored points show random mutants from each WT, with color
    indicating mutational distance.
    }
    \label{fig:protein}
\end{figure}

\paragraph{Direct Coupling Analysis on Protein Sequences:} Direct coupling analysis (DCA)~\cite{dca,calvanese2024parsimonious}
is the application of Boltzmann-machine generative modeling to protein
sequences. It defines a probability distribution over sequence
space through a pairwise Potts Hamiltonian.
Potts models inferred by DCA are commonly used to score natural
sequences and sequence variants, and changes in model energy are known to
correlate with changes in experimental activity or fitness~\cite{figliuzzi2016coevolutionary,russ2020evolution, chen2024epistatic}. We train a DCA model on natural beta-lactamase sequences. We use the Potts
energy as $E(x)$ and, analogously to the MNIST experiment, the CDE summed over
alignment positions as $S_{\mathrm{loc}}(x)$ (Appendix~\ref{app:dca}).

Natural beta-lactamase sequences form a broad energy--
entropy band (Fig.~\ref{fig:protein}), with Pearson correlation $r=0.95$
and fitted slope $\lambda=1.38$
(Table~\ref{tab:band-stats}). The central $80\%$ of the
natural-sequence energy distribution spans $151.00$ nats,
as measured by its interdecile range, while the full visible
distribution extends over approximately $200$ nats.

This natural energy range is substantially wider than the energy shift induced
by a small number of mutations. On average, one, five, and twenty random
substitutions increase the Potts energy by approximately 4, 8, and 20 nats,
respectively. Random amino-acid substitutions can therefore make a sequence
increasingly atypical relative to the local energy--entropy relation while its
raw Potts energy remains well within the global range occupied by natural
sequences (Fig.~\ref{fig:protein}). A mutant may consequently receive an apparently
ordinary energy when compared with the family as a whole, even though it is
unfavorable relative to natural sequences with comparable local entropy.

We quantify this effect by introducing random substitutions
at increasing mutational distance $k$ from selected natural
wild-type sequences. As mutations accumulate, the sequences
progressively move away from the natural band while often
remaining inside the broad training-energy distribution (Fig.~\ref{fig:protein}).
For comparison, we also evaluate the fast LLR score~\cite{ren2019likelihood}  $E-E_{\mathrm{bg}}$, using an independent-site background model fitted to the same beta-lactamase alignment as the DCA model.

For intermediate mutational distances, $k=2$--$6$, the AUROC
obtained using raw energy ranges from $0.06$ to $0.61$ across
the three WT energy backgrounds, whereas the AUROC obtained
using $F$ ranges from $0.72$ to $0.87$. For $k=7$--$20$,
$F$ reaches AUROCs between $0.98$ and $0.99$, compared with
$0.32$--$0.87$ for raw energy. Restricting the natural
reference to comparable $S_{\mathrm{loc}}$ values gives
AUROCs between $0.93$ and $1.00$ for the low-energy WT
background and between $0.78$ and $0.99$ for the high-energy
WT background
(Table~\ref{tab:corruption-auroc}). Interestingly, when a reference WT is available, $E-E_{\mathrm{WT}}$~\cite{hopf2017mutation} beats $F$ in 6 of 9 rows. This does not stray from our view: $E-E_{\mathrm{WT}}$ directly estimates the reference energy of Eq.~\eqref{eq:qrel}. Moreover, $F-F_{\mathrm{WT}}$ beats both in all 9 rows (Table~\ref{tab:corruption-auroc}).

These results indicate that the relevant signal is not necessarily a large
energy penalty associated with any individual residue, but the progressive
displacement of a sequence neighborhood from the natural energy--entropy band.
The local free-energy score therefore provides a more globally comparable
measure of sequence naturalness across different regions of the family
distribution.

This correction does not, however, fully solve the
single-mutation problem discussed in the Introduction.
The energy--entropy correction removes much of the systematic
difference between sequence backgrounds, but a single
substitution often produces only a small displacement from the
natural energy--entropy band. Consequently, even when $F$
provides a fairer comparison across wild-type backgrounds, one
mutant may still overlap strongly with natural sequences.

This is reflected in the $k=1$ detection results. For mutants
generated from low-energy WTs, the AUROC increases from
$0.01$ with $E$ to $0.66$ with $F$. For medium-energy WTs,
it increases from $0.21$ to $0.45$. For high-energy WTs,
however, it decreases from $0.52$ to $0.45$; restricting the
natural reference set to sequences with comparable
$S_{\mathrm{loc}}$ raises it only to $0.57$
(Table~\ref{tab:corruption-auroc}). Thus, $F$ substantially
reduces the dependence of mutation scores on the starting WT
energy, but a single substitution is not always large enough
to be reliably distinguished from natural variation.
Importantly, at $k=1$ these AUROCs mostly reflect the position of the WT in the natural score distribution: for $E$ they reproduce its percentile almost exactly ($0.01/0.21/0.52$ against $0.6/18/50$), and likewise for LLR ($0.01/0.08/0.90$ against $0.5/8/90$). This is also why some fall below $0.5$: mutants of the low-$E$ WT still have lower energy than almost all natural sequences. The highest AUROC for the high-energy WT is thus obtained by LLR ($0.90$ vs.\ $0.45$ for $F$) because that WT already lies at the $90$th percentile of natural LLR (Table~\ref{tab:corruption-auroc}).
Correlations of $E$ and $F$ with experimental fitness on two
mutational datasets are reported in Appendix~\ref{app:experimental-fitness}. As already visible in Fig.~\ref{fig:protein}, a single substitution displaces a sequence only slightly from the band: $F$ places the two wild-type backgrounds on a more comparable scale, but the pooled correlation with fitness improves only modestly ($r=-0.18$ for $E$, $-0.29$ for $F$), while within each background $F$ performs like $E$.

\begin{figure}[t]
    \centering
    \includegraphics[width=\columnwidth]{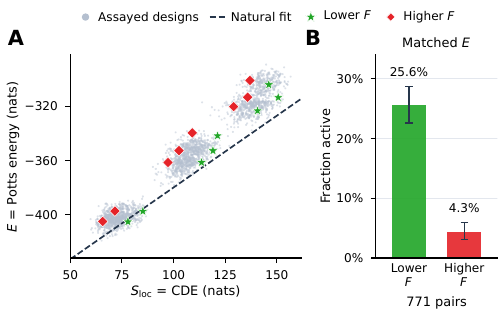}
    \caption{Activity of designed chorismate mutases at matched energy ($2{,}684$ DCA designs, $367$ active). \textbf{(A)} Designs and natural band in the $(S_{\mathrm{loc}},E)$ plane, with lower- and higher-$F$ members of representative pairs matched in $E$. \textbf{(B)} Fraction of active designs over all matched pairs, matched at target divergence (95\% Wilson intervals). The complementary comparison at matched $S_{\mathrm{loc}}$ is in Appendix~\ref{app:cm}.}
    \label{fig:cm}
\end{figure}

\begin{table}[t]
\centering
\footnotesize
\setlength{\tabcolsep}{4pt}
\begin{tabular}{@{}lrccc@{}}
\toprule
Divergence & $N$ & Dist. & $E$ & $F$\\
\midrule
All designs & 2{,}684 & 0.74 & 0.79 & \textbf{0.85}\\
20--25\% & 963 & 0.41 & 0.57 & \textbf{0.76}\\
40--45\% & 906 & 0.47 & 0.64 & \textbf{0.70}\\
60--65\% & 815 & 0.63 & 0.73 & \textbf{0.89}\\
\bottomrule
\end{tabular}
\caption{Activity AUROC of the chorismate-mutase designs of Fig.~\ref{fig:cm} ($367$ of $2{,}684$ active), overall and by target divergence from natural sequences. Dist.: distance to the closest natural sequence; $S_{\mathrm{loc}}$: CDE estimate from the DCA model; $E$: DCA energy; $F=E-\lambda S_{\mathrm{loc}}$. Lower scores predict activity.}
\label{tab:cm-auroc}
\end{table}

\paragraph{Experimental Activity as Objective Quality Judge:} Visual quality, as in Fig.~\ref{fig:quality}, while convincing, can be an arbitrary criterion for quality; protein function provides an objective one. We use $2{,}684$ chorismate-mutase sequences generated and assayed for activity in vivo~\cite{netti2026expanding} ($367$ active). The designs were targeted to $20$--$25\%$, $40$--$45\%$ and $60$--$65\%$ divergence from natural sequences, which are the three clusters of Fig.~\ref{fig:cm}. We score all these sequences with a DCA model~\cite{netti2026expanding}, and fit the energy--entropy band ($E$ versus CDE) on the $1{,}258$ natural sequences to define the score $F$ (Appendix~\ref{app:cm}). Lower-$F$ designs are more often active both at matched energy ($25.6\%$ vs.\ $4.3\%$; Fig.~\ref{fig:cm}) and at matched entropy ($19.8\%$ vs.\ $7.6\%$; Appendix~\ref{app:cm}). $F$ ranks active designs better than $E$ or the distance to the closest natural sequence, both overall and within each divergence range (Table~\ref{tab:cm-auroc}).

\section{Acknowledgments}
This work was supported by the AISSAI Center (CNRS), funded by the CNRS Foundation through a grant from Google, and by the Horizon Europe MSCA Staff Exchange project ``SIMBAD'' (grant agreement no.\ 101131463).

\bibliography{references}

\clearpage
\twocolumn[%
  \begin{center}
    {\LARGE\bfseries Appendix}\par\vspace{0.4em}
    {\small Supplementary material for \emph{Likelihood Is Not Sample Quality}}\par
  \end{center}
  \vspace{0.25in}
]
\appendix
\setcounter{topnumber}{3}\setcounter{bottomnumber}{2}\setcounter{totalnumber}{5}
\setcounter{dbltopnumber}{3}
\renewcommand{\topfraction}{0.9}\renewcommand{\bottomfraction}{0.6}
\renewcommand{\textfraction}{0.08}\renewcommand{\floatpagefraction}{0.75}
\renewcommand{\dbltopfraction}{0.9}\renewcommand{\dblfloatpagefraction}{0.75}

\setcounter{secnumdepth}{2}

\section{Models, Training, and Sampling Details}
\label{app:model-details}

\begin{table*}[!tp]
\centering
\footnotesize
\setlength{\tabcolsep}{4pt}
\begin{tabular*}{\textwidth}{@{\extracolsep{\fill}}llllccccc@{}}
\toprule
Dataset & Model & $E(x)$ & $S_{\mathrm{loc}}(x)$
& Pearson $r$ & $\lambda$
& $\operatorname{IDR}_{\mathrm{ref}}(E)$
& $\operatorname{IDR}_{\mathrm{ref}}(F)$ & $\sqrt{1-r^2}$ \\
\midrule
MNIST
& RBM
& Visible-state energy
& CDE
& 0.90 & 1.09 & 46.65 & 19.16 & 0.44 \\

Text
& TinyLlama
& Per token $-\log P$
& Per token $S$
& 0.97 & 0.82 & 1.38 & 0.29 & 0.24 \\

Beta-lactamase
& Potts / DCA
& Potts energy
& CDE
& 0.95 & 1.38 & 151.00 & 43.30 & 0.31 \\

CIFAR-10
& DDPM
& $\varepsilon$-prediction MSE
& JPEG-compressed size
& 0.86 & 25.50 & 66336 & 31275 & 0.51 \\
\bottomrule
\end{tabular*}
\caption{Model definitions and energy--entropy statistics on the data used to fit the band. Pearson $r$ measures the correlation between $E$ and $S_{\mathrm{loc}}$. The coefficient
$\lambda$ is the fitted slope of
$E(x)\approx\lambda S_{\mathrm{loc}}(x)+C$, with
$F(x)=E(x)-\lambda S_{\mathrm{loc}}(x)$. IDRs are reported in the
native units of each score. Because $\lambda$ is a least-squares slope, the ratio $\operatorname{IDR}(F)/\operatorname{IDR}(E)$ is close to $\sqrt{1-r^2}$ (last column).}
\label{tab:band-stats}
\end{table*}

\begin{table*}[!tp]
\centering
\footnotesize
\setlength{\tabcolsep}{3pt}
\begin{tabular*}{\textwidth}{@{\extracolsep{\fill}}lllcccccc@{}}
\toprule
Dataset & \shortstack[l]{\\Corrupted samples\\derived from} & Corruption
& \shortstack{AUROC\\($E$)}
& \shortstack{AUROC\\(LLR)}
& \shortstack{Domain\\baseline}
& \shortstack{AUROC\\($F$)}
& \shortstack{AUROC ($F$,\\$S_{\mathrm{loc}}$-lvl)}
& $F-F_{\mathrm{WT}}$ \\
\midrule
MNIST & Training digit ``1'' & Pixel flips ($p=0.0065$) & 0.60 & 0.84 & -- & 0.98 & \textbf{0.99} & -- \\
MNIST & Training digit ``0'' & Pixel flips ($p=0.0065$) & 0.94 & 0.76 & -- & 0.95 & \textbf{0.96} & -- \\
\midrule
Text & $S_{low}$ prompt resp. & Two-word swap & 0.55 & 0.63 & 0.66 & 0.97 & \textbf{0.98} & -- \\
Text & $S_{mid}$ prompt resp. & Two-word swap & 0.80 & 0.88 & 0.90 & \textbf{0.96} & \textbf{0.96} & -- \\
Text & $S_{high}$ prompt resp. & Two-word swap & 0.98 & 0.94 & \textbf{0.99} & 0.96 & 0.96 & -- \\
\midrule
Beta-lactamase & Low-$E$ WT & Rdm mut. ($k=1$) & 0.01 & 0.01 & 0.69 & 0.66 & 0.57 & \textbf{0.72} \\
Beta-lactamase & Low-$E$ WT & Rdm mut. ($k=2\text{--}6$) & 0.06 & 0.01 & 0.88 & 0.87 & \textbf{0.93} & 0.92 \\
Beta-lactamase & Low-$E$ WT & Rdm mut. ($k=7\text{--}20$) & 0.32 & 0.03 & 0.98 & 0.99 & \textbf{1.00} & \textbf{1.00} \\
\addlinespace
Beta-lactamase & Medium-$E$ WT & Rdm mut. ($k=1$) & 0.21 & 0.08 & 0.69 & 0.45 & 0.39 & \textbf{0.73} \\
Beta-lactamase & Medium-$E$ WT & Rdm mut. ($k=2\text{--}6$) & 0.30 & 0.10 & 0.86 & 0.72 & 0.73 & \textbf{0.91} \\
Beta-lactamase & Medium-$E$ WT & Rdm mut. ($k=7\text{--}20$) & 0.60 & 0.16 & 0.98 & 0.98 & 0.98 & \textbf{1.00} \\
\addlinespace
Beta-lactamase & High-$E$ WT & Rdm mut. ($k=1$) & 0.52 & \textbf{0.90} & 0.61 & 0.45 & 0.57 & 0.65 \\
Beta-lactamase & High-$E$ WT & Rdm mut. ($k=2\text{--}6$) & 0.61 & \textbf{0.91} & 0.84 & 0.74 & 0.78 & 0.90 \\
Beta-lactamase & High-$E$ WT & Rdm mut. ($k=7\text{--}20$) & 0.87 & 0.94 & 0.97 & 0.98 & \textbf{0.99} & \textbf{0.99} \\
\bottomrule
\end{tabular*}

\caption{Corruption-detection performance using raw energy $E$, a
likelihood-ratio baseline (LLR), and the entropy-corrected score $F$.
The LLR background model is an independent-pixel model for the RBM, a
unigram model for text, and an independent-site model for DCA, giving
the score $E-E_{\mathrm{bg}}$. The second column names the samples from which the corruptions are derived. AUROC($E$), AUROC(LLR), AUROC($F$) and the baselines use a pooled natural reference: all natural images, all natural continuations, or all $5{,}725$ natural sequences. In the
$S_{\mathrm{loc}}$-lvl evaluation, MNIST corruptions are compared
with natural images from the same digit class, text corruptions are
compared with uncorrupted responses from the same prompt class, and
protein mutants are compared with natural sequences whose
$S_{\mathrm{loc}}$ lies within $\pm 5$ nats of the WT
$S_{\mathrm{loc}}$. For proteins, $k$ is the mutational distance from
the WT sequence. Domain baselines: locally typical score for text~\cite{meister2023locally} (mean absolute difference between token surprisal and next-token entropy); $E-E_{\mathrm{WT}}$ for proteins~\cite{hopf2017mutation}, the energy relative to the nearest natural sequence, which for every mutant is its WT. $F-F_{\mathrm{WT}}$ is the free energy relative to the same sequence. With a pooled reference and small $k$, the AUROC approaches the percentile of the WT in the natural score distribution: the low-, medium- and high-energy WTs lie at the $0.6$th, $18$th and $50$th percentiles of natural $E$, the $0.5$th, $8$th and $90$th of natural LLR, and the $53$rd, $31$st and $35$th of natural $F$. The best AUROC in each row is shown in bold. Higher
AUROC indicates better separation.
}
\label{tab:corruption-auroc}
\end{table*}

\subsection{Restricted Boltzmann Machine (MNIST)}
\label{app:rbm}

\paragraph{Training dataset:}
We used the binarized MNIST dataset, which consists of $28\times28$ images of
handwritten digits. Each image was represented as a binary vector
$\pmb{x}=(x_1,\ldots,x_L)\in\{0,1\}^{L}$, with
$L=28\times28=784$, where $x_i=1$ denotes a black pixel and $x_i=0$ denotes
a white pixel. From the original set of 60,000 images, we used 50,000 images
for model training and held out the remaining 10,000 images as a validation
set.

\paragraph{Model:}
We modeled the binarized images using a Restricted Boltzmann Machine (RBM).
The observed components
$\pmb{x}=(x_1,\ldots,x_L)\in\{0,1\}^{L}$ constitute the visible variables
of the model and are coupled to a layer of $K$ binary hidden variables
$\pmb{z}=(z_1,\ldots,z_K)\in\{0,1\}^{K}$. The joint distribution of the
visible and hidden variables is
\begin{equation}
    P_\theta(\pmb{x},\pmb{z})
    =
    \frac{1}{Z_\theta}
    \exp\left[-\mathcal{H}_\theta(\pmb{x},\pmb{z})\right],
\end{equation}
where
\begin{equation}
    \mathcal{H}_\theta(\pmb{x},\pmb{z})
    =
    -\sum_{i=1}^{L}a_i x_i
    -\sum_{\mu=1}^{K}c_\mu z_\mu
    -\sum_{i=1}^{L}\sum_{\mu=1}^{K}
    x_iw_{i\mu}z_\mu
\end{equation}
is the Hamiltonian and
\begin{equation}
    Z_\theta
    =
    \sum_{\pmb{x},\pmb{z}}
    \exp\left[-\mathcal{H}_\theta(\pmb{x},\pmb{z})\right]
\end{equation}
is the partition function. The model parameters
$\theta=\{\pmb{a},\pmb{c},W\}$ comprise the visible biases $\pmb{a}$, the
hidden biases $\pmb{c}$, and the weight matrix
$W=\{w_{i\mu}\}$. The absence of visible--visible and hidden--hidden
interactions gives the RBM its characteristic bipartite structure.

The probability distribution over visible configurations is obtained by
analytically marginalizing over the hidden variables:
\begin{equation}
    P_\theta(\pmb{x})
    =
    \sum_{\pmb{z}\in\{0,1\}^{K}}
    P_\theta(\pmb{x},\pmb{z})
    =
    \frac{1}{Z_\theta}
    \exp\left[-E_\theta(\pmb{x})\right],
\end{equation}
where
\begin{equation}
    E_\theta(\pmb{x})
    =
    -\sum_{i=1}^{L}a_i x_i
    -
    \sum_{\mu=1}^{K}
    \log\left[
        1+
        \exp\left(
            c_\mu+\sum_{i=1}^{L}x_iw_{i\mu}
        \right)
    \right]
    \label{eq:rbm-visible-energy}
\end{equation}
is the effective energy of a visible configuration, hereafter referred to as
the visible energy. We used this quantity directly as the model-energy score:
\begin{equation}
    E(\pmb{x})=E_\theta(\pmb{x}).
\end{equation}

As a proxy for local entropy, we used the sum of the conditional entropies of
the visible variables. For $b\in\{0,1\}$, the conditional probability of
pixel $i$ given all remaining pixels is
\begin{equation}
    P_\theta(x_i=b\mid\pmb{x}_{-i})
    =
    \frac{
        \exp\left[-E_\theta(x_i=b,\pmb{x}_{-i})\right]
    }{
        \displaystyle
        \sum_{b'=0}^{1}
        \exp\left[-E_\theta(x_i=b',\pmb{x}_{-i})\right]
    }.
    \label{eq:rbm-conditional}
\end{equation}
The local-entropy proxy is then defined as
\begin{equation}
    S_{\mathrm{loc}}(\pmb{x})
    =
    -\sum_{i=1}^{L}\sum_{b=0}^{1}
    P_\theta(x_i=b\mid\pmb{x}_{-i})
    \log P_\theta(x_i=b\mid\pmb{x}_{-i}).
    \label{eq:rbm-local-entropy}
\end{equation}
Pixels whose values are strongly determined by the remainder of the image
contribute little to $S_{\mathrm{loc}}$, whereas locally ambiguous pixels
contribute more.

\paragraph{Hyperparameters and model training:}
The model parameters were learned by maximizing the average log-likelihood
of the training data,
\begin{equation}
    \mathcal{L}(\theta\mid\mathcal{D})
    =
    \mathbb{E}_{\mathcal{D}}
    \left[
        \log P_\theta(\pmb{x})
    \right]
    =
    -\mathbb{E}_{\mathcal{D}}
    \left[
        E_\theta(\pmb{x})
    \right]
    -\log Z_\theta,
\end{equation}
where
\begin{equation}
    \mathcal{D}
    =
    \left\{
        \pmb{x}^{(m)}
    \right\}_{m=1}^{M}
\end{equation}
denotes the training dataset and
$\mathbb{E}_{\mathcal{D}}[\cdot]$ denotes an empirical average over its
samples.

The likelihood gradient can be written as
\begin{equation}
    \nabla_{\theta}\mathcal{L}
    =
    -
    \mathbb{E}_{\mathcal{D}}
    \left[
        \nabla_{\theta}E_\theta(\pmb{x})
    \right]
    +
    \mathbb{E}_{P_\theta}
    \left[
        \nabla_{\theta}E_\theta(\pmb{x})
    \right].
\end{equation}
The first term, commonly referred to as the positive phase, was evaluated
directly from the training data. The second term, known as the negative
phase, requires expectations under the model distribution and was estimated
using the Parallel Trajectory Tempering (PTT) algorithm~\cite{bereux2026equilibriumtrainingenergybasedmodels, Bereux2025_ptt}.

The training hyperparameters are reported in
Table~\ref{tab:hyperparams_ptt}. We used the final training checkpoint, which
also achieved the highest log-likelihood on the validation set.

\begin{table}[!htbp]
    \centering
    \begin{tabular}{lc}
        \toprule
        \textbf{Hyperparameter} & \textbf{Value} \\
        \midrule
        Number of hidden units       & $500$ \\
        Number of parameter updates  & $5\times10^{5}$ \\
        Maximum learning rate        & $10^{-2}$ \\
        Learning-rate schedule       & \texttt{mult\_optim} \\
        Increment                    & $10$ \\
        Gibbs steps between updates  & $2$ \\
        Number of Markov chains      & $10^{3}$ \\
        Optimizer                    & \texttt{cossim} \\
        \bottomrule
    \end{tabular}
    \caption{Hyperparameters used to train the RBM on binarized MNIST using
    Parallel Trajectory Tempering.}
    \label{tab:hyperparams_ptt}
\end{table}

\paragraph{Sampling:}
We generated 10,000 configurations from the trained RBM, matching the number
of images in the validation set. Samples were generated using block Gibbs
sampling. The bipartite structure of the RBM makes the hidden variables
conditionally independent given the visible variables and the visible
variables conditionally independent given the hidden variables. The
corresponding conditional distributions are
\begin{equation}
    P_\theta(z_\mu=1\mid\pmb{x})
    =
    \sigma\left(
        c_\mu+\sum_{i=1}^{L}w_{i\mu}x_i
    \right)
\end{equation}
and
\begin{equation}
    P_\theta(x_i=1\mid\pmb{z})
    =
    \sigma\left(
        a_i+\sum_{\mu=1}^{K}w_{i\mu}z_\mu
    \right),
\end{equation}
where
\begin{equation}
    \sigma(u)=\frac{1}{1+\exp(-u)}
\end{equation}
is the logistic function.

Each Markov chain was initialized from an independently generated random
binary visible configuration. We then alternated between sampling all hidden
variables from $P_\theta(\pmb{z}\mid\pmb{x})$ and all visible variables from
$P_\theta(\pmb{x}\mid\pmb{z})$. One complete update of the hidden and visible
layers was counted as one Gibbs step. Each chain was evolved for 1000 Gibbs
steps, and the final visible configuration was retained as a generated MNIST
sample.

\subsection{Denoising Diffusion Probabilistic Model (CIFAR-10)}
\label{app:ddpm}

\paragraph{Dataset and pretrained checkpoint:}
We used the CIFAR-10 dataset, which contains $32\times32$ RGB images from ten
classes: airplane, automobile, bird, cat, deer, dog, frog, horse, ship, and
truck. Images were represented as tensors
$\pmb{x}_0\in[-1,1]^{3\times32\times32}$. The reference set used to fit the
energy--entropy band comprised 4,096 images from the CIFAR-10 training split,
with the ten classes represented approximately uniformly.

We used the publicly available pretrained checkpoint
\texttt{google/ddpm-cifar10-32}, an unconditional denoising diffusion
probabilistic model with a U-Net noise-prediction network. The released
checkpoint was used without additional training.

\paragraph{Model and energy proxy:}
The forward diffusion process progressively corrupts a clean image
$\pmb{x}_0$ by adding Gaussian noise. At diffusion time $t$, the noisy image
is sampled as
\begin{equation}
    \pmb{x}_t
    =
    \sqrt{\bar{\alpha}_t}\,\pmb{x}_0
    +
    \sqrt{1-\bar{\alpha}_t}\,\pmb{\varepsilon},
    \qquad
    \pmb{\varepsilon}\sim\mathcal{N}(\pmb{0},I),
    \label{eq:ddpm-forward}
\end{equation}
where
\begin{equation}
    \alpha_t=1-\beta_t,
    \qquad
    \bar{\alpha}_t=\prod_{s=1}^{t}\alpha_s.
\end{equation}
The pretrained model uses $T=1000$ diffusion steps and a linear variance
schedule from $\beta_1=10^{-4}$ to $\beta_T=2\times10^{-2}$.

The U-Net
$\pmb{\varepsilon}_{\theta}(\pmb{x}_t,t)$ predicts the Gaussian noise added
to the clean image. The simplified DDPM objective for an individual image is
\begin{equation}
    \mathcal{L}_{\mathrm{simple}}(\pmb{x}_0)
    =
    \mathbb{E}_{t,\pmb{\varepsilon}}
    \left[
        \left\|
            \pmb{\varepsilon}
            -
            \pmb{\varepsilon}_{\theta}(\pmb{x}_t,t)
        \right\|_2^2
    \right].
    \label{eq:ddpm-simple-objective}
\end{equation}
This objective is related to the variational likelihood objective but is not
itself an exact negative log-likelihood. We therefore use a Monte Carlo
estimate of the per-image denoising loss as an energy proxy.

For each image, we evaluated the noise-prediction error at a set
$\mathcal{T}_{64}$ of 64 approximately equally spaced diffusion times between
$t=1$ and $t=T-1$. The operational score was
\begin{equation}
    E(\pmb{x}_0)
    =
    \frac{T-1}{|\mathcal{T}_{64}|}
    \sum_{t\in\mathcal{T}_{64}}
    \left\|
        \pmb{\varepsilon}_t
        -
        \pmb{\varepsilon}_{\theta}
        \left(
            \sqrt{\bar{\alpha}_t}\,\pmb{x}_0
            +
            \sqrt{1-\bar{\alpha}_t}\,\pmb{\varepsilon}_t,
            t
        \right)
    \right\|_2^2,
    \label{eq:ddpm-energy-proxy}
\end{equation}
where an independent Gaussian-noise realization
$\pmb{\varepsilon}_t$ was drawn at each evaluated time. The prefactor
rescales the subsampled sum to the scale of the complete diffusion
trajectory. This overall normalization does not affect the analysis because
the fitted coefficient $\lambda$ rescales accordingly.

Because Eq.~\eqref{eq:ddpm-energy-proxy} is a Monte Carlo estimate, we also
recomputed the scores by averaging over ten independent noise seeds. The
energy--entropy relation and the selected high- and low-$F$ images remained
stable under this averaging.

\paragraph{Local-entropy proxy:}
We used JPEG-compressed image size as the local-entropy proxy. Each image was
clipped to $[-1,1]$, converted to 8-bit RGB values, and compressed in memory
at JPEG quality 95. We defined
\begin{equation}
    S_{\mathrm{loc}}(\pmb{x}_0)
    =
    8B_{\mathrm{JPEG}}(\pmb{x}_0),
    \label{eq:ddpm-local-entropy}
\end{equation}
where $B_{\mathrm{JPEG}}(\pmb{x}_0)$ is the compressed size in bytes, so that
$S_{\mathrm{loc}}$ is measured in bits.

Images with uniform backgrounds, smooth color regions, and regular
structures are generally more compressible, whereas images containing
heterogeneous textures and fine-scale variation require more bits. JPEG size
therefore provides a simple model-independent proxy for image complexity. It
should be interpreted as an operational local-entropy proxy rather than as
the exact entropy of an image-space macrostate.

\paragraph{Sampling:}
We generated 2,048 images from the pretrained model using all 1,000 steps of
the standard reverse DDPM process. Sampling began from independent Gaussian
noise configurations,
$\pmb{x}_T\sim\mathcal{N}(\pmb{0},I)$, and used random seed 0. The generated
images were scored using the same diffusion-time subsampling and JPEG
settings used for the reference images. The value of $\lambda$ fitted on the
CIFAR-10 reference set was retained unchanged when computing $F$ for the
generated samples.

\begin{table}[!htbp]
    \centering
    \begin{tabular}{lc}
        \toprule
        \textbf{Analysis parameter} & \textbf{Value} \\
        \midrule
        Reference images            & $4,096$ \\
        Generated images            & $2,048$ \\
        Reverse-diffusion steps      & $1,000$ \\
        Sampling batch size          & $512$ \\
        Scoring timesteps            & $64$ \\
        JPEG quality                 & $95$ \\
        Sampling seed                & $0$ \\
        \bottomrule
    \end{tabular}
    \caption{Sampling and scoring settings used for the CIFAR-10 DDPM
    analysis.}
    \label{tab:ddpm-settings}
\end{table}

\subsection{TinyLlama (Text)}
\label{app:llm}

\paragraph{Dataset and pretrained checkpoint:}
We used the publicly available pretrained checkpoint
\texttt{TinyLlama/TinyLlama-1.1B-Chat-v1.0}
\cite{zhang2024tinyllama}. TinyLlama is a causal language
model with approximately 1.1 billion parameters. Its base model was
pretrained on approximately three trillion tokens from the SlimPajama and
StarCoderData corpora, which contain general-domain text and source code,
respectively. We used the released checkpoint without any additional
training.

\paragraph{Model:}
Let $\pmb{x}=(x_1,\ldots,x_T)$ denote a tokenized text of length $T$.
TinyLlama assigns an autoregressive probability to the sequence:
\begin{equation}
    P_\theta(\pmb{x})
    =
    \prod_{t=1}^{T}
    P_\theta(x_t\mid\pmb{x}_{<t}),
\end{equation}
where $\pmb{x}_{<t}=(x_1,\ldots,x_{t-1})$ is the context preceding token
$x_t$.

We defined the energy as the mean negative log-probability of the observed
tokens:
\begin{equation}
    E(\pmb{x})
    =
    -\frac{1}{T}
    \sum_{t=1}^{T}
    \log P_\theta(x_t\mid\pmb{x}_{<t}).
    \label{eq:tinyllama-energy}
\end{equation}
Thus, $E(\pmb{x})$ is the average token-level surprisal assigned by the
model, expressed in nats per token.

As the local-entropy proxy, we used the mean entropy of the model's
next-token distribution:
\begin{equation}
    S_{\mathrm{loc}}(\pmb{x})
    =
    -\frac{1}{T}
    \sum_{t=1}^{T}
    \sum_{v\in\mathcal{V}}
    P_\theta(v\mid\pmb{x}_{<t})
    \log P_\theta(v\mid\pmb{x}_{<t}),
    \label{eq:tinyllama-local-entropy}
\end{equation}
where $\mathcal{V}$ is the tokenizer vocabulary. Predictable contexts, in
which the probability is concentrated on a small number of possible tokens,
have low local entropy, whereas contexts admitting many plausible
continuations have higher local entropy. Both quantities were averaged over
the non-padding tokens of the generated continuation, excluding the prompt.

\paragraph{Sampling:}
We generated text using the following three prompts:
\texttt{The months of the year are:},
\texttt{The Pythagorean theorem implies that}, and
\texttt{In a distant future}. These prompts were selected to represent
contexts with different levels of next-token uncertainty.

For each prompt, we generated 100 independent continuations, giving a total
of 300 generated texts. We used stochastic autoregressive sampling with
temperature $1.0$, top-$p$ equal to $0.95$, and top-$k$ equal to $50$. Each
continuation contained at most 60 newly generated tokens. The complete
sampling settings are summarized in
Table~\ref{tab:tinyllama-sampling}.

\begin{table}[!htbp]
    \centering
    \begin{tabular}{lc}
        \toprule
        \textbf{Sampling parameter} & \textbf{Value} \\
        \midrule
        Number of prompts          & $3$ \\
        Continuations per prompt   & $100$ \\
        Total generated texts      & $300$ \\
        Maximum new tokens         & $60$ \\
        Temperature                & $1.0$ \\
        Top-$p$                     & $0.95$ \\
        Top-$k$                     & $50$ \\
        \bottomrule
    \end{tabular}
    \caption{Sampling settings used to generate the TinyLlama text
    continuations.}
    \label{tab:tinyllama-sampling}
\end{table}

\subsection{Direct Coupling Analysis (Beta-Lactamase)}
\label{app:dca}

\paragraph{Training dataset:}
Beta-lactamases are enzymes that hydrolyze the beta-lactam ring of
beta-lactam antibiotics and constitute an important mechanism of bacterial
antibiotic resistance. We considered a multiple-sequence alignment (MSA) of
$M=5578$ beta-lactamase sequences. Following preprocessing, each sequence
contained $L=222$ aligned positions. Each position was represented using an
alphabet of size $q=21$, consisting of the 20 standard amino acids and the
alignment-gap symbol \texttt{-}. DCA operates directly on this fixed-length
alignment, capturing both residue conservation at individual positions and
coevolutionary dependencies between pairs of positions.

\paragraph{Model:}
We inferred a fully connected \texttt{bmDCA} model using the
\texttt{adabmDCA} implementation
\cite{Rosset2025adabmDCA,Muntoni2021adabmDCA}. An aligned sequence is denoted
by $\pmb{a}=(a_1,\ldots,a_L)$, where
$a_i\in\{1,\ldots,q\}$. The model assigns a probability to each aligned
sequence according to
\begin{equation}
    P_\theta(\pmb{a})
    =
    \frac{1}{Z_\theta}
    \exp\left[-E_\theta(\pmb{a})\right],
\end{equation}
where $Z_\theta$ is the partition function and
\begin{equation}
    E_\theta(\pmb{a})
    =
    -\sum_{i=1}^{L}h_i(a_i)
    -\sum_{i<j}J_{ij}(a_i,a_j)
    \label{eq:dca-energy}
\end{equation}
is the Potts energy. The fields $h_i(a)$ describe the preference for state
$a$ at position $i$, whereas the couplings $J_{ij}(a,b)$ describe statistical
dependencies between states $a$ and $b$ at positions $i$ and $j$,
respectively. Since the model is fully connected, a coupling matrix is
inferred for every pair of distinct alignment positions.

We used the Potts energy directly as the model-energy score:
\begin{equation}
    E(\pmb{a})=E_\theta(\pmb{a}).
\end{equation}
As a proxy for local entropy, we used the sum of the conditional entropies
over all alignment positions. The conditional probability of observing state
$b$ at position $i$, given the remainder of the sequence, is
\begin{equation}
    P_\theta(a_i=b\mid\pmb{a}_{-i})
    =
    \frac{
        \exp\left[
            h_i(b)+\sum_{j\neq i}J_{ij}(b,a_j)
        \right]
    }{
        \displaystyle
        \sum_{c=1}^{q}
        \exp\left[
            h_i(c)+\sum_{j\neq i}J_{ij}(c,a_j)
        \right]
    },
    \label{eq:dca-conditional}
\end{equation}
where the ordering of the coupling indices is adjusted according to whether
$i<j$ or $j<i$. The local-entropy proxy is then defined as
\begin{equation}
    S_{\mathrm{loc}}(\pmb{a})
    =
    -\sum_{i=1}^{L}\sum_{b=1}^{q}
    P_\theta(a_i=b\mid\pmb{a}_{-i})
    \log P_\theta(a_i=b\mid\pmb{a}_{-i}).
    \label{eq:dca-local-entropy}
\end{equation}
Conserved or strongly context-constrained positions contribute little to
$S_{\mathrm{loc}}$, whereas positions compatible with multiple amino-acid or
gap states contribute more.

\paragraph{Hyperparameters and model training:}
The model parameters were inferred by Boltzmann-machine learning using the
settings of the associated \texttt{adabmDCA} notebook. The negative phase of
the likelihood gradient was estimated using Persistent Contrastive
Divergence (PCD). Specifically, $10^4$ persistent Markov chains were evolved
for 10 Gibbs sweeps between successive parameter updates.

Training was terminated when the Pearson correlation between the empirical
and model two-site connected correlations reached the target value of
$0.95$. The complete training settings are reported in
Table~\ref{tab:dca-hyperparameters}.

\begin{table}[!htbp]
    \centering
    \begin{tabular}{lc}
        \toprule
        \textbf{Hyperparameter} & \textbf{Value} \\
        \midrule
        Model                      & Fully connected \texttt{bmDCA} \\
        Pseudocount                & $0.1$ \\
        Number of persistent chains & $10^{4}$ \\
        Gibbs sweeps per update    & $10$ \\
        Target Pearson correlation & $0.95$ \\
        Learning rate              & $0.05$ \\
        Training algorithm         & PCD \\
        MCMC update                & Gibbs \\
        \bottomrule
    \end{tabular}
    \caption{Hyperparameters used to infer the fully connected Potts model
    with \texttt{adabmDCA}.}
    \label{tab:dca-hyperparameters}
\end{table}

\section{Free Energy as a Measure of Quality: Detailed Derivation}
\label{app:freeenergy}

In the main text we introduced two requirements for a pointwise quality
score. First, the score should preserve the energy ordering within a
macrostate. Second, samples
drawn from different macrostates should be centered on the same typical score.
This prevents a low-entropy macrostate from being judged systematically better
than a high-entropy one merely because its probability mass is concentrated
over fewer microstates.

There is a possible third, closely related requirement that was not stated
explicitly in the main text, but is satisfied naturally by the
macrostate-relative energy: the quality assigned to a microstate should not
depend on how frequently its macrostate is represented in the training
distribution. If, for instance, the digit ``1'' were to appear twice as often
as the digit ``0'' in the training data, the score should not judge ones to be
better for that reason alone. A quality score should therefore be insensitive
to such a reweighting.

We now state these requirements more precisely and show why they select the
macrostate-relative energy used in the main text. Let $\mathcal{M}_k$ denote a
macrostate, let $\pi_k$ denote its frequency in the training distribution, and
let
\begin{equation}
q_k(x)
=
p_{\mathrm{data}}(x\mid\mathcal{M}_k)
\label{eq:app-conditional-distribution}
\end{equation}
be the conditional distribution of microstates within it. Assuming, as in the
idealized argument of the main text, that the macrostates do not overlap, for
$x\in\mathcal{M}_k$ we have
\begin{equation}
p_{\mathrm{data}}(x)=\pi_k q_k(x).
\label{eq:app-data-decomposition}
\end{equation}
Under ideal maximum-likelihood learning, $p_\theta=p_{\mathrm{data}}$, and the
model energy is therefore
\begin{equation}
\begin{aligned}
E(x)
&=-\log p_\theta(x)\\
&=-\log\pi_k-\log q_k(x),
\qquad x\in\mathcal{M}_k.
\end{aligned}
\label{eq:app-energy-decomposition}
\end{equation}
Equation~\eqref{eq:app-energy-decomposition} separates two conceptually
different contributions. The term $-\log q_k(x)$ is the surprisal of the
particular microstate relative to other microstates in the same macrostate.
The term $-\log\pi_k$, instead, depends only on how frequently the entire
macrostate occurs in the training distribution, and carries no information
about the relative quality of microstates within it.

Using the convention that lower scores correspond to higher quality, the
three desired conditions for a score $Q(x)$ are the following.
\begin{enumerate}
    \item \textbf{Intra-macrostate consistency.} For
    $x,y\in\mathcal{M}_k$,
    \begin{equation}
    q_k(x)>q_k(y)
    \quad\Longrightarrow\quad
    Q(x)<Q(y),
    \label{eq:app-condition-ordering}
    \end{equation}
    so that the ordering under $q_k$ is preserved within each macrostate.

    \item \textbf{Global comparability of macrostates.} A typical sample from
    each macrostate should have the same expected score. Since a common
    additive constant is irrelevant, we set this common value to zero:
    \begin{equation}
    \mathbb{E}_{X\sim q_k}[Q(X)]=0
    \qquad\text{for every }k.
    \label{eq:app-condition-centering}
    \end{equation}

    \item \textbf{Training-frequency invariance of microstate quality.}
    Consider a reweighting $\pi_k\mapsto\widetilde{\pi}_k$ that leaves every
    conditional distribution $q_k$ unchanged. The score of a fixed microstate
    should then remain unchanged:
    \begin{equation}
    \widetilde{Q}(x)=Q(x),
    \qquad x\in\mathcal{M}_k.
    \label{eq:app-condition-frequency}
    \end{equation}
    A common additive constant introduced by the energy convention would not
    affect any ranking; what is forbidden is a macrostate-dependent shift.
\end{enumerate}

Raw energy satisfies only the first of these conditions. For two microstates
$x,y\in\mathcal{M}_k$, the frequency term is identical and cancels in their
difference,
\begin{equation}
E(x)-E(y)
=-\log q_k(x)+\log q_k(y),
\label{eq:app-within-energy-difference}
\end{equation}
so that a larger $q_k$ implies a lower energy, as required.

Raw energy does not, however, center different macrostates on a common value.
Taking its expectation over samples drawn from $\mathcal{M}_k$ gives
\begin{equation}
\begin{aligned}
\mathbb{E}_{X\sim q_k}[E(X)]
&=-\log\pi_k+
  \mathbb{E}_{X\sim q_k}[-\log q_k(X)]\\
&=-\log\pi_k+H(q_k),
\end{aligned}
\label{eq:app-mean-energy}
\end{equation}
where
\begin{equation}
H(q_k)
=-\mathbb{E}_{X\sim q_k}[\log q_k(X)]
\label{eq:app-conditional-entropy}
\end{equation}
is the entropy of the within-macrostate distribution. A typical raw energy
therefore depends both on the entropy $H(q_k)$ and on the training frequency
$\pi_k$. Two equally valid macrostates can consequently have different typical
energies either because one contains more accessible microstates or because
one occurs more frequently in the training set.

Raw energy also violates training-frequency invariance. If the macrostate
weights are changed from $\pi_k$ to $\widetilde{\pi}_k$ while $q_k$ is kept
fixed, then
\begin{equation}
\widetilde{E}(x)
=-\log\widetilde{\pi}_k-\log q_k(x),
\qquad x\in\mathcal{M}_k,
\label{eq:app-reweighted-energy}
\end{equation}
and hence
\begin{equation}
\widetilde{E}(x)-E(x)
=-\log\frac{\widetilde{\pi}_k}{\pi_k}.
\label{eq:app-energy-frequency-shift}
\end{equation}
Every microstate in $\mathcal{M}_k$ receives the same shift, but the shift
depends on $k$. It therefore changes the apparent quality of the macrostate
relative to the others, even though the within-macrostate distribution $q_k$
and all of its microstates are unchanged.

The reference energy introduced in the main text removes both unwanted
effects. Define
\begin{equation}
E_k^{\mathrm{ref}}
\equiv
\mathbb{E}_{X\sim q_k}[E(X)].
\label{eq:app-reference-definition}
\end{equation}
Equation~\eqref{eq:app-mean-energy} then yields the
reference-energy--entropy identity
\begin{equation}
E_k^{\mathrm{ref}}
=H(q_k)-\log\pi_k.
\label{eq:app-reference-entropy}
\end{equation}
We write the resulting exact macrostate-relative score as $Q^{\star}$,
reserving the symbol $F$ for the energy-minus-entropy score used throughout
the main text:
\begin{equation}
Q^{\star}(x)
=E(x)-E_{\mathcal{M}(x)}^{\mathrm{ref}}.
\label{eq:app-reference-score}
\end{equation}
For $x\in\mathcal{M}_k$, substituting
Eqs.~\eqref{eq:app-energy-decomposition} and
\eqref{eq:app-reference-entropy} gives
\begin{equation}
\begin{aligned}
Q^{\star}(x)
&=
\big[-\log\pi_k-\log q_k(x)\big]
-\big[-\log\pi_k+H(q_k)\big]\\
&=-\log q_k(x)-H(q_k),
\end{aligned}
\label{eq:app-reference-excess-surprisal}
\end{equation}
the excess surprisal of a microstate relative to the mean surprisal of its own
macrostate.

Equation~\eqref{eq:app-reference-excess-surprisal} makes all three properties
explicit. First, the subtraction of $H(q_k)$ does not depend on the particular
microstate $x$, so the ordering induced by $q_k(x)$ is preserved. Second,
\begin{equation}
\mathbb{E}_{X\sim q_k}[Q^{\star}(X)]
=H(q_k)-H(q_k)=0
\label{eq:app-reference-centered}
\end{equation}
for every $k$, so typical samples from all macrostates are centered on the
same score. Third, the final expression contains no $\pi_k$: under a change
$\pi_k\mapsto\widetilde{\pi}_k$ the shift in the energy of a microstate equals
the shift in the reference energy of its macrostate,
\begin{equation}
\widetilde{E}(x)-E(x)
=
\widetilde{E}_k^{\mathrm{ref}}-E_k^{\mathrm{ref}}
=-\log\frac{\widetilde{\pi}_k}{\pi_k},
\label{eq:app-reference-cancellation}
\end{equation}
and the two cancel in $E(x)-E_k^{\mathrm{ref}}$. The quality assigned to each
microstate is therefore invariant to the representation frequency of its
macrostate in the training distribution.

We can now connect this exact score to the energy--entropy expression used in
the main text. Write
\begin{equation}
S_k=H(q_k)
\label{eq:app-macrostate-entropy}
\end{equation}
for the entropy of macrostate $\mathcal{M}_k$, and consider the score
\begin{equation}
F(x)=E(x)-S_k,
\qquad x\in\mathcal{M}_k.
\label{eq:app-energy-minus-entropy}
\end{equation}
Combining Eqs.~\eqref{eq:app-reference-entropy} and
\eqref{eq:app-reference-score}, we obtain
\begin{equation}
F(x)
=Q^{\star}(x)-\log\pi_k.
\label{eq:app-entropy-reference-relation}
\end{equation}
This identifies exactly the approximation made when the entropy is subtracted
instead of the full reference energy: the entropy-dependent baseline is
removed completely, and the only term remaining relative to the exact
frequency-invariant score is the macrostate-frequency term $-\log\pi_k$.

In the balanced setting considered in the main derivation, $\pi_k=1/K$ for
every $k$, and Eq.~\eqref{eq:app-entropy-reference-relation} becomes
\begin{equation}
F(x)
=Q^{\star}(x)+\log K.
\label{eq:app-balanced-equivalence}
\end{equation}
The difference is a single global constant, independent of both $x$ and $k$.
The two scores $F=E-S_k$ and $Q^{\star}=E-E_k^{\mathrm{ref}}$ are therefore
equivalent: they give the same ranking, the same comparison between
macrostates, and the same quality score up to an arbitrary choice of zero. At
the macrostate level, the same statement is the energy--entropy band condition
\begin{equation}
E_k^{\mathrm{ref}}-S_k=\log K
\qquad\text{for every }k.
\label{eq:app-balanced-band}
\end{equation}

If the frequencies $\pi_k$ are not constant, $F$ is no longer exactly
frequency-invariant. The resulting error is nevertheless known in closed form,
\begin{equation}
F(x)-Q^{\star}(x)=-\log\pi_k,
\qquad x\in\mathcal{M}_k,
\label{eq:app-frequency-error}
\end{equation}
and no entropy-dependent error remains in this idealized setting. Moreover,
the error in comparing two macrostates depends only on the logarithm of their
frequency ratio: if macrostate $a$ is $r$ times more frequent than macrostate
$b$, so that $\pi_a=r\pi_b$, then
\begin{equation}
\begin{aligned}
&\big[F(x_a)-Q^{\star}(x_a)\big]
-\big[F(x_b)-Q^{\star}(x_b)\big]\\
&\hspace{35mm}
=-\log\frac{\pi_a}{\pi_b}
=-\log r.
\end{aligned}
\label{eq:app-relative-frequency-error}
\end{equation}
The more frequent macrostate is consequently shifted toward lower scores, but
the magnitude of the shift grows only logarithmically.

For example, even if one macrostate appears $1000$ times more often than
another in the training set, the induced relative shift is
\begin{equation}
\left|\log\frac{\pi_a}{\pi_b}\right|
=\log(1000)
=3\log(10)
\simeq 6.91\ \mathrm{nats}.
\label{eq:app-thousandfold-example}
\end{equation}
A thousand-fold difference in representation therefore produces a shift of
only about seven nats, which is modest relative to the hundreds of nats over
which the energy varies in the training data used in this work. One important detail, however, is that while the energy and the entropy are each of order $L$, the dimension of the data, $F$ is their difference, which can in principle be of order one, comparable with the frequency-induced shift. For this reason, we test empirically whether unbalanced frequencies affect the score: in a Gaussian mixture model with up to $100$-fold imbalance, we find that they have little impact on corruption detection (Appendix~\ref{app:gmm}).

\section{Logarithmic Scaling of the Corruption Penalty}
\label{app:scaling}

\subsection{Pairwise spin model}
\label{app:scaling-theory}

We consider a binary pairwise model
\begin{equation}
p_\theta(x)
=
\frac{1}{Z_\theta}
\exp\!\Big[
\sum_k h_k x_k
+
\sum_{k<\ell} J_{k\ell}\,x_k x_\ell
\Big],
\label{eq:app-bm}
\end{equation}
with $x_k\in\{0,1\}$, trained by maximum likelihood to reproduce the one- and
two-point statistics of the data. Here $h_k$ are the fields and $J_{k\ell}$ the
couplings.

Let $x^0$ be a valid datapoint with $x_i^0 = 0$, and let $x^\star$ be the
one-site corrupted state activating site $i$,
\begin{equation}
x_i^\star = 1,
\qquad
x_j^\star = x_j^0
\quad (j\neq i).
\end{equation}
We assume $x_i = 1$ is never observed in the data,
$\langle x_i\rangle_{\mathrm{data}} = 0$, from which every pairwise feature
involving it is also absent,
$\langle x_i x_j\rangle_{\mathrm{data}} = 0$ for $j\neq i$.

The energy difference between the two states is
\begin{equation}
\Delta E_i(x^0)
=
E_\theta(x^\star) - E_\theta(x^0).
\end{equation}
Since they differ only at site $i$, all terms not involving $i$, and the
$\log Z_\theta$ contribution, cancel:
\begin{equation}
\Delta E_i(x^0)
=
-h_i
-
\sum_{j\neq i} J_{ij}\,x_j^0 .
\label{eq:app-deltaE-exact}
\end{equation}

\paragraph{Late stage, early regime.}
We introduce two approximations.

\emph{Assumption 1 (Rare-state regime).}
At late training the unseen state is strongly suppressed, so
\begin{equation}
m_i = P_\theta(x_i = 1) \ll 1 .
\end{equation}

\emph{Assumption 2 (Weak contextual structure).}
Since the corrupted state never appears in the data, we approximate
\begin{equation}
P_\theta(x_j = 1 \mid x_i = 1)
\simeq
m_j .
\label{eq:app-independence}
\end{equation}
This is most accurate when the corruption lies outside the support of the data.
As we discuss below, this assumption holds at the beginning of this regime---the
early-late stage of training---but eventually breaks down; we will analyze what
happens then in the late-late stage later.

\emph{Derivation.}
The mean-field effective field at site $i$ and its activation probability are
\begin{equation}
H_i
=
h_i
+
\sum_{j\neq i} J_{ij}\,m_j ,
\qquad
m_i
=
\sigma(H_i).
\label{eq:app-Hi}
\end{equation}
In the rare-state regime $H_i \ll 0$, so $m_i \simeq e^{H_i}$.

Maximum-likelihood training updates the field and couplings as
\begin{equation}
\frac{d h_i}{d N_{\mathrm{it}}}
=
-\eta\, m_i ,
\qquad
\frac{d J_{ij}}{d N_{\mathrm{it}}}
\simeq
-\eta\, m_i m_j ,
\label{eq:app-updates}
\end{equation}
where $\eta$ is the learning rate and $N_{\mathrm{it}}$ the number of
iterations, using
$\langle x_i x_j\rangle_\theta \simeq m_i m_j$ from
Eq.~\eqref{eq:app-independence}. Comparing the two,
$d J_{ij}/d N_{\mathrm{it}} \simeq m_j\, d h_i/d N_{\mathrm{it}}$, and treating
$m_j$ as slowly varying,
\begin{equation}
J_{ij}
\simeq
m_j\, h_i + b_{ij} ,
\label{eq:app-Jh}
\end{equation}
with $b_{ij}$ constant in $N_{\mathrm{it}}$. Substituting into
Eq.~\eqref{eq:app-Hi} gives $H_i \simeq C_i\, h_i + B_i$, where
\begin{equation}
C_i = 1 + \sum_{j\neq i} m_j^2 ,
\qquad
B_i = \sum_{j\neq i} m_j\, b_{ij} .
\label{eq:app-CiBi}
\end{equation}
Hence
\begin{equation}
\frac{d H_i}{d N_{\mathrm{it}}}
\simeq
C_i\,\frac{d h_i}{d N_{\mathrm{it}}}
=
-\eta\, C_i\, m_i
\simeq
-\eta\, C_i\, e^{H_i} .
\label{eq:app-Hdyn}
\end{equation}
As the unseen state becomes rarer, the force suppressing it decays
exponentially.

Separating variables and integrating from $N_0$, with $H_i(N_0)=H_i^0$,
\begin{equation}
e^{-H_i(N_{\mathrm{it}})}
=
e^{-H_i^0}
+
\eta\, C_i\,(N_{\mathrm{it}} - N_0) ,
\end{equation}
so that at large $N_{\mathrm{it}}$,
\begin{equation}
H_i(N_{\mathrm{it}})
=
-\log N_{\mathrm{it}} + O(1) .
\end{equation}
From Eqs.~\eqref{eq:app-CiBi} and~\eqref{eq:app-Jh},
\begin{equation}
\begin{aligned}
h_i(N_{\mathrm{it}})
&=
-\frac{\log N_{\mathrm{it}}}{C_i}
+ O(1) ,
\\[2pt]
J_{ij}(N_{\mathrm{it}})
&=
-\frac{m_j \log N_{\mathrm{it}}}{C_i}
+ O(1) .
\end{aligned}
\label{eq:app-scaling}
\end{equation}

Substituting into the exact penalty~\eqref{eq:app-deltaE-exact},
\begin{equation}
\begin{aligned}
\Delta E_i(x^0, N_{\mathrm{it}})
&=
\alpha \log N_{\mathrm{it}} + O(1) ,\\
\alpha
&=
\frac{1 + \sum_{j\neq i} m_j\, x_j^0}
     {1 + \sum_{j\neq i} m_j^2} ,
\end{aligned}
\label{eq:app-corruption-penalty}
\end{equation}
Thus, the penalty grows only
logarithmically in $N_{\mathrm{it}}$; gaining an extra $\Delta$ nats needs
$N_{\mathrm{it}} \sim e^{\Delta/\alpha}$ iterations, so pushing the corruption
beyond the raw-energy range of valid data demands exponentially more training.

\paragraph{Late stage, late regime.}
The approximation $P_\theta(x_j=1\mid x_i=1)\simeq m_j$ is useful only while
the couplings $J_{ij}$ are small. At later times, training makes these
couplings negative. Therefore, activating the forbidden site $i$ also
suppresses the neighbouring sites. In this regime, sites $i$ and $j$ can no
longer be treated as independent. In particular, their joint probability is
not well approximated by
\begin{equation}
P_\theta(x_i=1,x_j=1)\simeq m_i m_j.
\end{equation}
Instead, we use the exact identity
\begin{equation}
P_\theta(x_i=1,x_j=1)
=
P_\theta(x_i=1)\,
P_\theta(x_j=1\mid x_i=1).
\end{equation}

To describe this dependence, define
\begin{equation}
c_j
\equiv
P_\theta(x_j=1\mid x_i=1).
\label{eq:app-cj-def}
\end{equation}
The model moment and the corresponding coupling update are therefore
\begin{equation}
\langle x_i x_j\rangle_\theta = m_i c_j,
\qquad
\frac{dJ_{ij}}{dN_{\mathrm{it}}}
=
-\eta\,m_i c_j .
\label{eq:app-coupling-update-late}
\end{equation}
Thus, the early-late approximation amounts to replacing $c_j$ by $m_j$.

Within the same single-site mean-field approximation used above, conditioning
on $x_i=1$ adds $J_{ij}$ to the effective field of site $j$. Hence
\begin{equation}
c_j
\simeq
\sigma(H_j+J_{ij})
=
\frac{m_j e^{J_{ij}}}
     {1-m_j+m_j e^{J_{ij}}}.
\label{eq:app-cj-sigmoid}
\end{equation}
When $J_{ij}\simeq0$, Eq.~\eqref{eq:app-cj-sigmoid} gives $c_j\simeq m_j$,
recovering the independence approximation used in the early-late stage. For
$J_{ij}<0$, instead, $c_j<m_j$: observing $x_i=1$ makes the activation of site
$j$ less likely.

For a strongly negative coupling,
\begin{equation}
c_j
\simeq
\frac{m_j}{1-m_j}\,e^{J_{ij}}
\equiv
\bar m_j e^{J_{ij}},
\qquad
\bar m_j=\frac{m_j}{1-m_j}.
\label{eq:app-cj-limit}
\end{equation}
Therefore, as $J_{ij}$ becomes more negative, $c_j$ becomes smaller and the
coupling update slows down.

Using
\begin{equation}
\frac{dh_i}{dN_{\mathrm{it}}}=-\eta m_i
\end{equation}
together with Eq.~\eqref{eq:app-coupling-update-late}, the common factor $m_i$
cancels:
\begin{equation}
\frac{dJ_{ij}}{dh_i}
=
c_j
\simeq
\bar m_j e^{J_{ij}}.
\label{eq:app-Jflow}
\end{equation}
Treating $m_j$ as slowly varying and integrating from a reference time $N_0$
gives
\begin{equation}
e^{-J_{ij}(N_{\mathrm{it}})}
=
e^{-J_{ij}(N_0)}
+
\bar m_j
\bigl[h_i(N_0)-h_i(N_{\mathrm{it}})\bigr].
\label{eq:app-Jij-general}
\end{equation}
For simplicity, if $J_{ij}(N_0)\simeq0$, $h_i(N_0)\simeq0$, and
$h_i(N_{\mathrm{it}})\simeq-\log N_{\mathrm{it}}$ at leading order, then
\begin{equation}
J_{ij}(N_{\mathrm{it}})
\simeq
-\log\!\left(1+\bar m_j\log N_{\mathrm{it}}\right).
\label{eq:app-Jij-refined}
\end{equation}
Consequently,
\begin{equation}
J_{ij}
=
-\log\log N_{\mathrm{it}}+O(1),
\qquad
c_j
=
O\!\left(\frac{1}{\log N_{\mathrm{it}}}\right).
\label{eq:app-loglog}
\end{equation}

The field $h_i$ therefore changes on the larger $\log N_{\mathrm{it}}$ scale,
whereas the couplings change only on the smaller
$\log\log N_{\mathrm{it}}$ scale. Substituting these orders into the exact
energy difference in Eq.~\eqref{eq:app-deltaE-exact} gives
\begin{equation}
\Delta E_i(x^0,N_{\mathrm{it}})
=
\log N_{\mathrm{it}}
+
O\!\left(\log\log N_{\mathrm{it}}\right).
\label{eq:app-penalty-refined}
\end{equation}
Thus, the leading slope approaches $1$ and no longer depends on the particular
context $x^0$. The context can still affect the smaller
$O(\log\log N_{\mathrm{it}})$ correction.

In summary, the corruption penalty grows logarithmically in both regimes. In
the early-late stage,
\begin{equation}
\Delta E_i(x^0,N_{\mathrm{it}})
\simeq
\alpha(x^0)\log N_{\mathrm{it}},
\end{equation}
with the context-dependent coefficient in
Eq.~\eqref{eq:app-corruption-penalty}. At very late times,
\begin{equation}
\label{eq:late_mf}
\Delta E_i(x^0,N_{\mathrm{it}})
=
\log N_{\mathrm{it}}
+
O\!\left(\log\log N_{\mathrm{it}}\right).
\end{equation}
In either regime, increasing the penalty by a fixed amount requires a
multiplicative increase in training time.

\subsection{Exponential-family generalization}
\label{app:exponential}

The same logarithmic behavior appears more generally when a model contains
nonnegative features that are never active in the data. Consider
\begin{equation}
p_{\theta,\beta}(x)
=
\frac{1}{Z(\theta,\beta)}
f(x)
\exp\!\left[
\theta^\top\phi(x)+\beta^\top\psi(x)
\right],
\qquad x\in\mathcal S,
\label{eq:app-expfam}
\end{equation}
where $\phi(x)\geq0$ and
$\langle\phi\rangle_{\mathrm{data}}=0$. The vector $\psi$ contains the
remaining features, and we assume that its parameters $\beta$ remain finite.

Because the features $\phi$ are absent from the data, gradient ascent gives
\begin{equation}
\frac{d\theta_i}{dt}
=
-\langle\phi_i\rangle_{\mathrm{model}}.
\label{eq:app-theta-flow}
\end{equation}
Let
\begin{equation}
\mathcal S_0
=
\{x\in\mathcal S:\phi(x)=0\}
\end{equation}
be the set on which the unseen features are inactive. The partition function
can be split as
\begin{equation}
Z=Z_0+Z_1,
\end{equation}
where $Z_0$ is the contribution from $\mathcal S_0$ and $Z_1$ is the
contribution from the remaining states. At late training, $Z_1\ll Z_0$, so
\begin{equation}
\frac{d\theta}{dt}
\simeq
-\frac{1}{Z_0}\nabla_\theta Z_1.
\end{equation}
Since $Z_1$ is a positive sum of exponentials of
$\theta^\top\phi(x)$, this is the usual exponential-loss dynamics for
separable data. Invoking the standard max-margin result for exponential losses
\cite{soudry2018implicit}, its leading behavior is
\begin{equation}
\theta(t)
=
-w^\star\log t+o(\log t),
\label{eq:app-theta-log}
\end{equation}
where the direction $w^\star$ is the minimum-norm vector in parameter space satisfying
\begin{equation}
\begin{aligned}
w^\star
&=
\arg\min_w \|w\|^2,
\\
\text{subject to}\qquad
w^\top\phi(x)
&\geq 1
\quad
\text{for every }x\notin\mathcal S_0 .
\end{aligned}
\label{eq:app-maxmargin}
\end{equation}.

\paragraph{Pairwise model.}
For the pairwise model,
\begin{equation}
\phi(x)
=
\left(x_i,\{x_ix_j\}_{j\neq i}\right).
\end{equation}
If $x_i=1$ and all its neighbours are off, then only the first feature is
active. The constraint in Eq.~\eqref{eq:app-maxmargin} therefore requires a
field weight $w_h\geq1$. Choosing $w_h=1$ already gives unit margin to
\emph{every} configuration with $x_i=1$, independently of the values of the
neighbouring sites. The coupling features $x_i x_j$ are therefore not needed
to satisfy any additional constraint. Since every nonzero coupling weight
would increase $\|w\|^2$ without improving the smallest margin, the
minimum-norm solution sets all of them to zero:
\begin{equation}
w^\star
=
\left(1,\{0\}_{j\neq i}\right).
\label{eq:app-wstar-pairwise}
\end{equation}

This result directly reconciles the max-margin argument with the late-late
mean-field calculation since equations~\eqref{eq:app-theta-log}
and~\eqref{eq:app-wstar-pairwise} imply
\begin{equation}
h_i
=
-\log N_{\mathrm{it}}+o(\log N_{\mathrm{it}}),
\qquad
J_{ij}
=
o(\log N_{\mathrm{it}})
\label{eq:app-pairwise-maxmargin-scaling}
\end{equation}

which yields the same scaling as eq.~\ref{eq:late_mf}.

\subsection{Numerical Verification}
\label{app:scaling-numerics}

We tested the logarithmic scaling in a fully connected pairwise model with
$L=10$ binary variables. The model contains $L=10$ fields and
$\binom{L}{2}=45$ independent couplings, for a total of 55 trainable
parameters. The fields control the activation probability of individual
variables, whereas the couplings describe the statistical dependencies
between pairs of variables.

To construct the data distribution, we sampled the parameters of an
underlying pairwise model according to
\begin{equation}
    h_k^{\mathrm{true}}
    \sim
    \mathcal{N}(0,0.8^2),
    \qquad
    J_{k\ell}^{\mathrm{true}}
    \sim
    \mathcal{N}(0,0.7^2),
    \quad k<\ell .
\end{equation}
We then conditioned the resulting distribution on $x_0=0$, so that
configurations with $x_0=1$ were completely absent from the data. A second
pairwise model, with the same parameterization, was initialized with all
fields and couplings equal to zero and trained by maximum likelihood for
$3\times10^5$ parameter updates using a learning rate $\eta=0.05$. Since the
state space contains only $2^{10}=1024$ configurations, the partition
function, model marginals, and likelihood gradients were evaluated exactly,
without Monte Carlo sampling.

We randomly selected 40 probe configurations from the 400 most probable
configurations of the data distribution. For every probe $x^0$, the corrupted
configuration $x^\star$ was obtained by changing $x_0^0=0$ into
$x_0^\star=1$, while leaving all other variables unchanged. The corresponding
energy penalty,
$\Delta E_0(x^0,N_{\mathrm{it}})$, was recorded at 600 approximately
logarithmically spaced checkpoints. For each probe, we fitted
\begin{equation}
\begin{aligned}
    \Delta E_0(x^0,N_{\mathrm{it}})
    &=
    \alpha_{\mathrm{fit}}(x^0)
    \log N_{\mathrm{it}}
    +
    b(x^0)
\end{aligned}
\label{eq:app-alpha-fit}
\end{equation}
over the late-training interval
$10^3\leq N_{\mathrm{it}}\leq3\times10^5$.

For comparison, we evaluated the coefficient predicted by the early-late
mean-field approximation in Eq.~\eqref{eq:app-corruption-penalty},
\begin{equation}
    \alpha_{\mathrm{MF}}(x^0)
    =
    \frac{
        1+\sum_{j\neq0}m_jx_j^0
    }{
        1+\sum_{j\neq0}m_j^2
    },
    \label{eq:app-alpha-mf}
\end{equation}
using the data marginals
$m_j=\langle x_j\rangle_{\mathrm{data}}$.

\begin{figure*}[!tp]
    \centering
    \includegraphics[width=\textwidth]
    {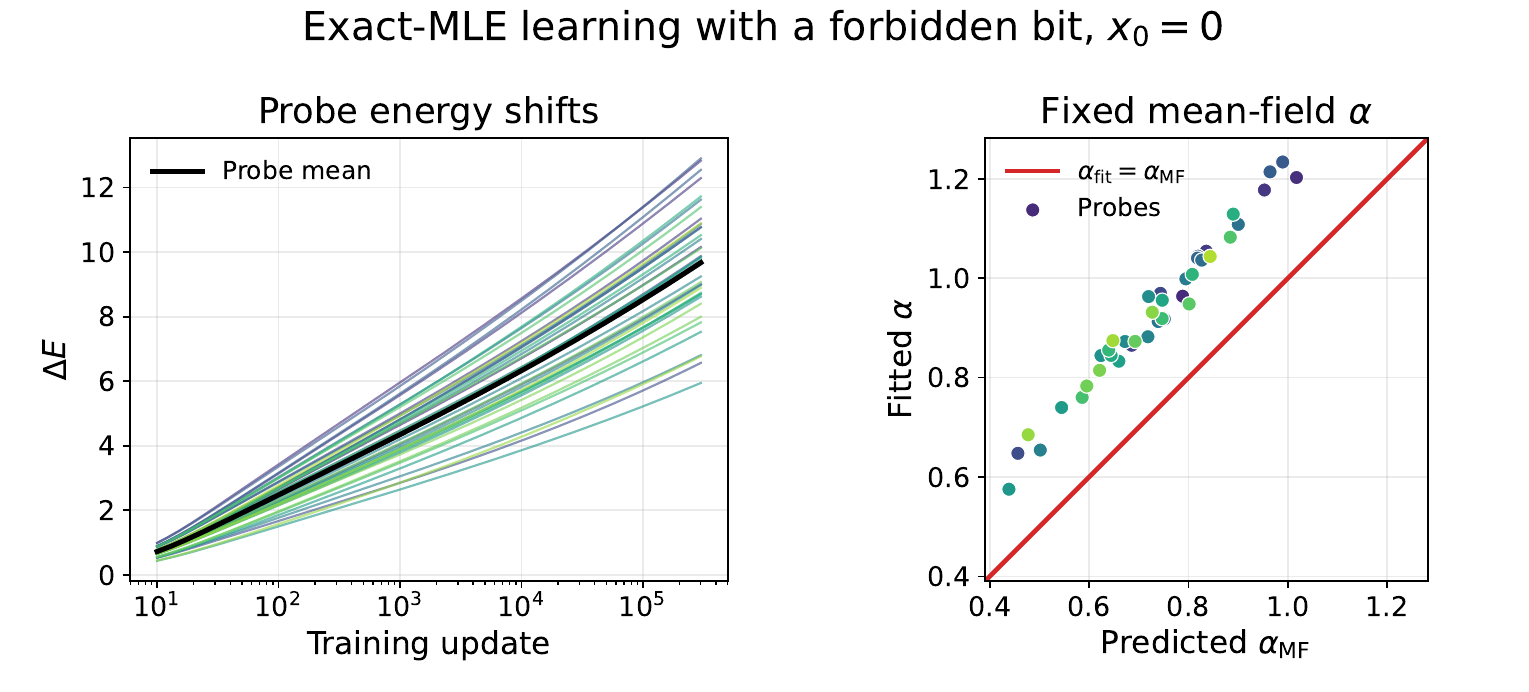}
    \caption{
        Numerical verification of the logarithmic corruption penalty.
        Left: energy penalties for 40 probe configurations during exact
        maximum-likelihood training; the black curve denotes their mean.
        Right: slopes fitted for $N_{\mathrm{it}}\geq10^3$ compared with the
        prediction of Eq.~\eqref{eq:app-alpha-mf}. The red line denotes
        equality.
    }
    \label{fig:exact-mle-scaling}
\end{figure*}

As shown in Fig.~\ref{fig:exact-mle-scaling}, the corruption penalties are
approximately linear in $\log N_{\mathrm{it}}$, recovering the predicted
logarithmic scaling
\begin{equation}
    \Delta E_0(x^0,N_{\mathrm{it}})
    \sim
    \alpha(x^0)\log N_{\mathrm{it}}.
\end{equation}
Moreover, the variation of the fitted coefficient
$\alpha_{\mathrm{fit}}(x^0)$ across different probe contexts is approximately
reproduced by the early-late mean-field prediction
$\alpha_{\mathrm{MF}}(x^0)$.

\subsection{Empirical Verification of the Scaling and Training Dynamics in the MNIST RBM}
\label{app:scaling-empirical}

We empirically tested the predicted scaling by monitoring the visible-energy
penalty throughout RBM training. For each natural MNIST image $\pmb{x}$ and
its corrupted counterpart $\pmb{x}^{\star}$, we measured
\begin{equation}
    \Delta E(\pmb{x})
    =
    E(\pmb{x}^{\star})-E(\pmb{x}).
\end{equation}
The average penalty was tracked separately for digits 0 and 1 as a function
of the number of training updates. We also monitored the complete
visible-energy distributions of the natural and corrupted images at
$N_{\mathrm{it}}\simeq3\times10^3$,
$3.3\times10^4$, and $5\times10^5$.

\begin{figure*}[!tp]
    \centering
    \includegraphics[width=\textwidth]
    {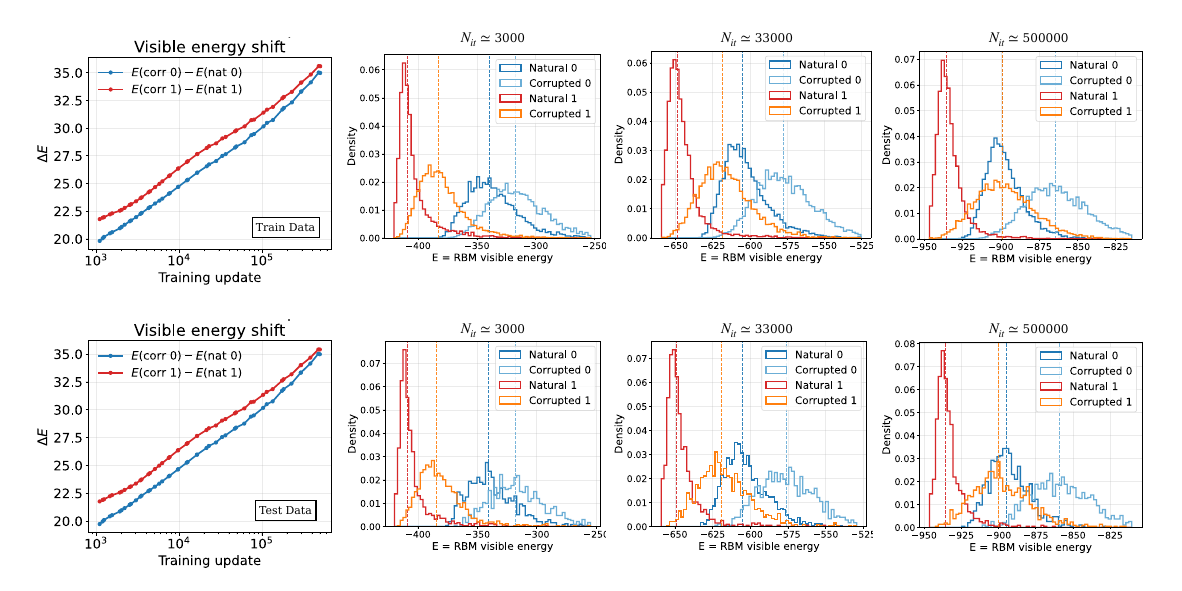}
    \caption{
        Empirical scaling and training dynamics of the MNIST RBM. The top row
        shows results for the training set, while the bottom row shows the
        corresponding results for the test set. The first column reports the
        mean visible-energy penalty for corrupted images of digits 0 and 1
        throughout training. The remaining columns show the visible-energy
        distributions of natural and corrupted images at three training
        checkpoints. Vertical dashed lines indicate the corresponding mean
        energies.
    }
    \label{fig:rbm-training-dynamics}
\end{figure*}

As shown in Fig.~\ref{fig:rbm-training-dynamics}, the corruption penalty grows approximately linearly with $\log N_{\mathrm{it}}$, consistently with the predicted logarithmic scaling. At the same time, the energy distributions of natural and corrupted images become progressively separated over the course of training. The analogous behavior observed on the training and test sets indicates that this separation reflects the learned model dynamics rather than memorization of the training examples.

\section{Low-Temperature Sampling of the MNIST RBM}
\label{app:mnist-lowT}

\begin{figure}[!htbp]
\centering
\includegraphics[width=\columnwidth]{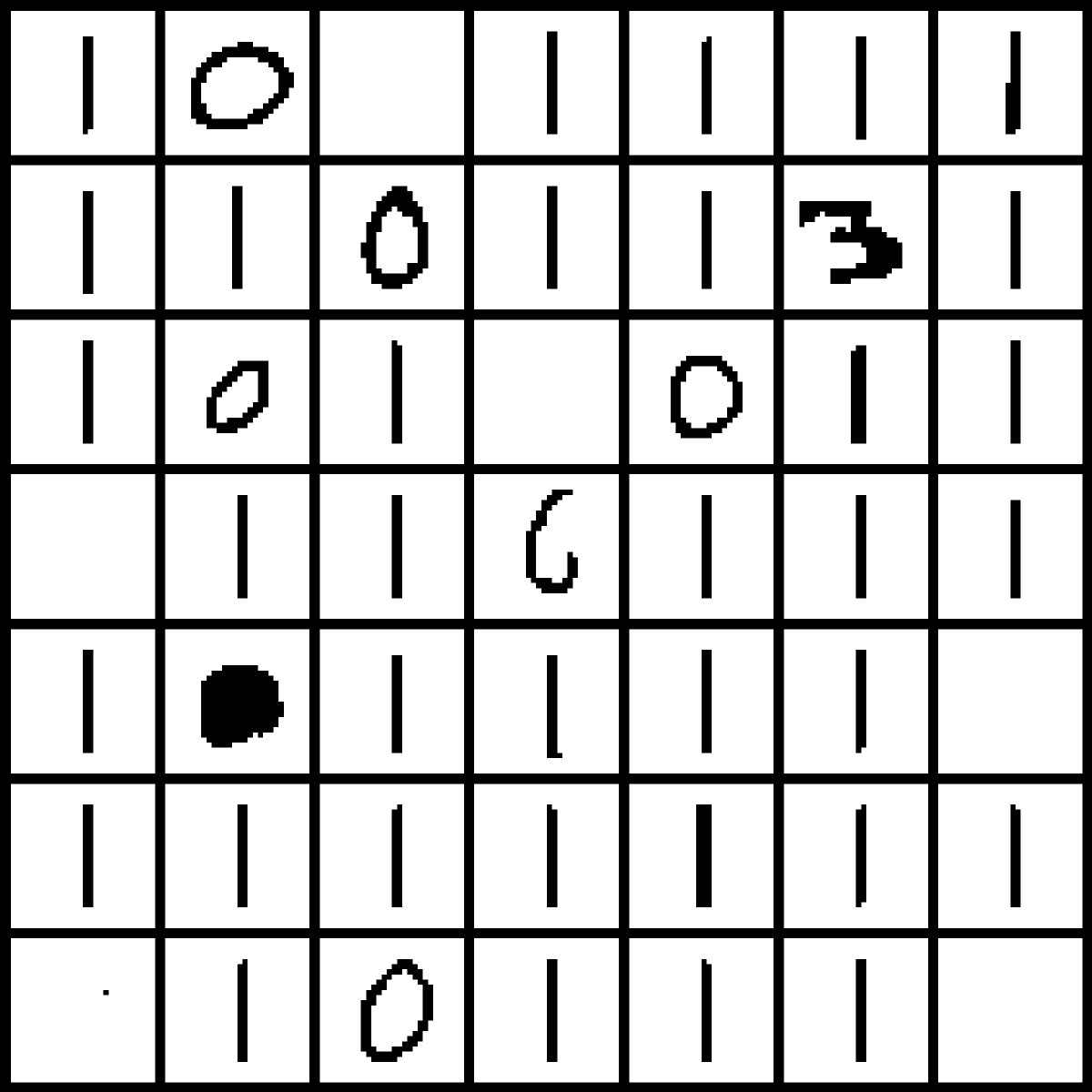}
\caption{Samples generated from the MNIST RBM at $T=0.5$. Generation
concentrates on the digit ``1'', and in particular on a recurring low-energy
configuration with $E \simeq -951$.}
\label{fig:lowT}
\end{figure}

Sampling at temperature $T$ requires drawing from
$P_\theta^{(T)}(x) \propto \exp[-E_\theta(x)/T]$. For an RBM this cannot be
obtained by simply rescaling all parameters, because the visible energy
$E_\theta(x)$ depends non-linearly on the hidden biases and weights through the
term $\log[1+\exp(c_\mu + \sum_i x_i w_{i\mu})]$. We therefore used the standard
construction of replicating the hidden layer: to sample at $T=1/n$ with integer
$n$, the $K$ hidden units are duplicated $n$ times, each copy retaining the
original biases $c$ and weights $W$, while the visible biases are multiplied by
$n$. The resulting model is again an RBM, with visible energy
\begin{equation}
\begin{aligned}
E'_\theta(x)
&=
-n\sum_{i=1}^{L} a_i x_i
\\
&\quad
-n\sum_{\mu=1}^{K}
\log\!\Big[1+e^{\,c_\mu + \sum_i x_i w_{i\mu}}\Big]
\\
&=
n\,E_\theta(x),
\end{aligned}
\end{equation}
so that its equilibrium distribution is exactly $P_\theta^{(1/n)}$. For $T=0.5$
we used $n=2$, i.e.\ two copies of the hidden layer and doubled visible fields.
Because the replicated model remains bipartite, block Gibbs sampling applies
unchanged; we ran $10^6$ Gibbs steps.

As shown in Fig.~\ref{fig:lowT}, the generated set is strongly shifted towards
the digit ``1'', which dominates the samples; a single low-energy ``1''
configuration with $E \simeq -951$ is reproduced repeatedly. This is the
behavior predicted by the free-energy interpretation of the main text: lowering
$T$ reduces the effective entropy weight $\lambda_{\mathrm{eff}}(T)=T\lambda$,
so the entropy compensation sustaining the population of broader macrostates is
progressively removed and the low-energy, low-entropy class becomes
exponentially favored. The mode collapse observed here is therefore a
predictable consequence of the energy--entropy tradeoff rather than a failure of
training.

\section{Quality at Matched Energy Controls}
\label{app:energy_control}

\begin{figure*}[!tp]
    \centering
    \includegraphics[width=\textwidth]{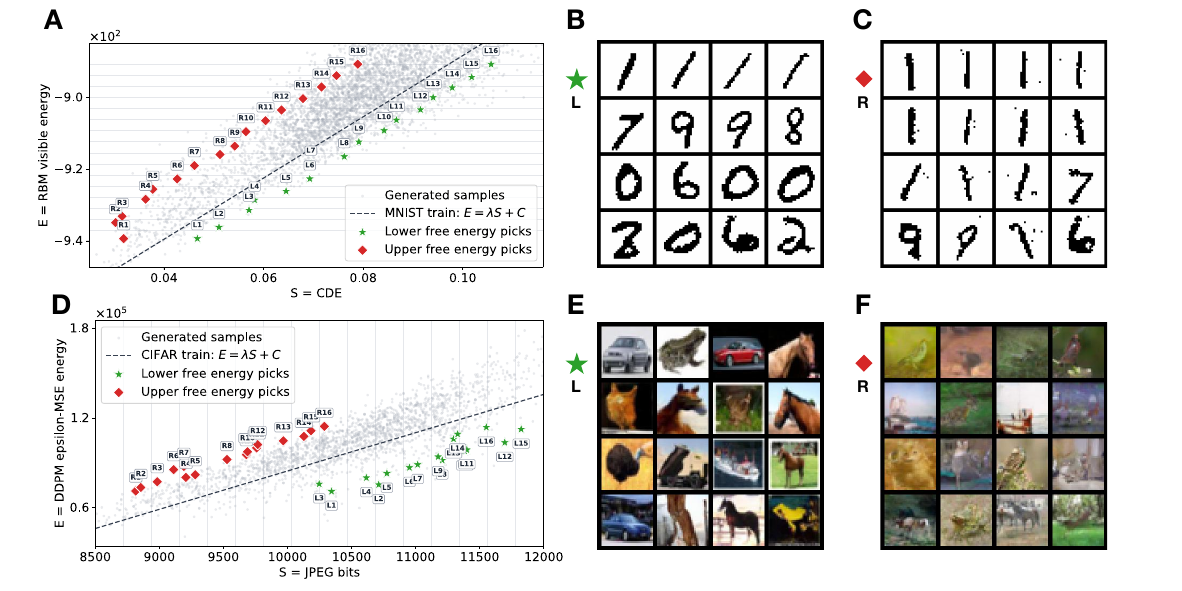}
    \caption{\textbf{Free-energy quality control at matched energy, for MNIST
    (A--C) and CIFAR-10 (D--F).}
    \textbf{(A, D)} Generated samples in the $(S, E)$ plane, with
    $S = \mathrm{CDE}$ for the MNIST RBM and $S = \text{JPEG bits}$ for the
    CIFAR-10 DDPM; the dashed line is the training band $E = \lambda S + C$.
    Green stars mark lower-free-energy picks (L1--L16) and red diamonds mark
    upper-free-energy picks (R1--R16).
    \textbf{(B, E)} The lower-$F$ picks (L, green star).
    \textbf{(C, F)} The upper-$F$ picks (R, red diamond).}
    \label{fig:energy-control}
\end{figure*}

In the main text we compare samples at matched local entropy
$S_{\mathrm{loc}}$. Here we perform the complementary control, comparing
lower- and upper-$F$ samples at matched energy $E$, for both the MNIST RBM
(Fig.~\ref{fig:energy-control}A--C) and the CIFAR-10 DDPM
(Fig.~\ref{fig:energy-control}D--F). Because the two groups are selected to
share essentially the same energy, $E$ does not vary between them, and any
difference in quality must originate from the entropy term entering $F$ rather
than from the energy. As shown in Fig.~\ref{fig:energy-control}, the lower-$F$
picks are clean and recognizable, whereas the upper-$F$ picks of comparable
energy are noisy, fragmented, or distorted. Together with the
matched-$S_{\mathrm{loc}}$ comparison of the main text, this isolates the
two terms in turn and shows that the quality ordering cannot be attributed to
either energy or entropy alone.

\section{CIFAR-10: Energy--Entropy Band and Class Structure}
\label{app:cifar-band}

\begin{figure*}[!tp]
\centering
\includegraphics[width=\textwidth]{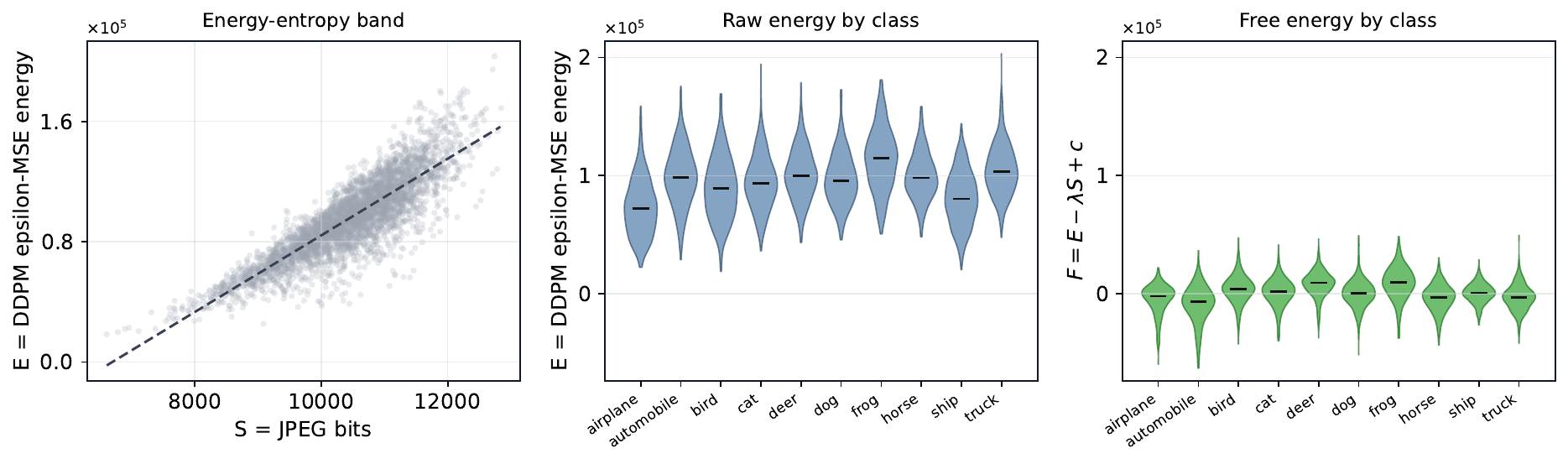}
\caption{\textbf{Energy--entropy band and class-dependent score structure
for the CIFAR-10 DDPM.}
\textbf{Left:} DDPM noise-prediction energy proxy $E$ against JPEG-compressed
size $S_{\mathrm{loc}}$ for the CIFAR-10 reference images; the dashed line is
the ordinary-least-squares fit $E=\lambda S_{\mathrm{loc}}+C$.
\textbf{Center:} Class-conditional distributions of the raw energy proxy.
\textbf{Right:} Corresponding distributions of
$F$}
\label{fig:cifar-band}
\end{figure*}

The CIFAR-10 reference images occupy a broad, approximately linear band in the
$(S_{\mathrm{loc}}, E)$ plane (Fig.~\ref{fig:cifar-band}, left), so a
substantial fraction of the variation in the raw energy proxy is associated
with image complexity rather than quality.

This dependence also produces systematic differences between categories
(Fig.~\ref{fig:cifar-band}, center): classes containing many simple
backgrounds, such as airplanes and ships, occupy lower raw-energy regions,
whereas visually more variable classes have higher characteristic energies.
Subtracting the fitted entropy contribution brings the class medians onto a
more comparable scale (Fig.~\ref{fig:cifar-band}, right).

\section{Beta-Lactamase: Correlation with Experimental Fitness DMS}
\label{app:experimental-fitness}

We compared two deep mutational scanning (DMS) maps from the B1
metallo-$\beta$-lactamase family, VIM-2 and NDM-1. The experiments measured
the fitness effects of single amino-acid substitutions in separate
experimental selections. To compare the two maps on a common relative scale,
we shifted the fitness values so that the wild type of each sequence
background is zero~\cite{chen2020vim,chen2024epistatic}.

\begin{figure}[!htbp]
  \centering
  \includegraphics[width=1\linewidth]{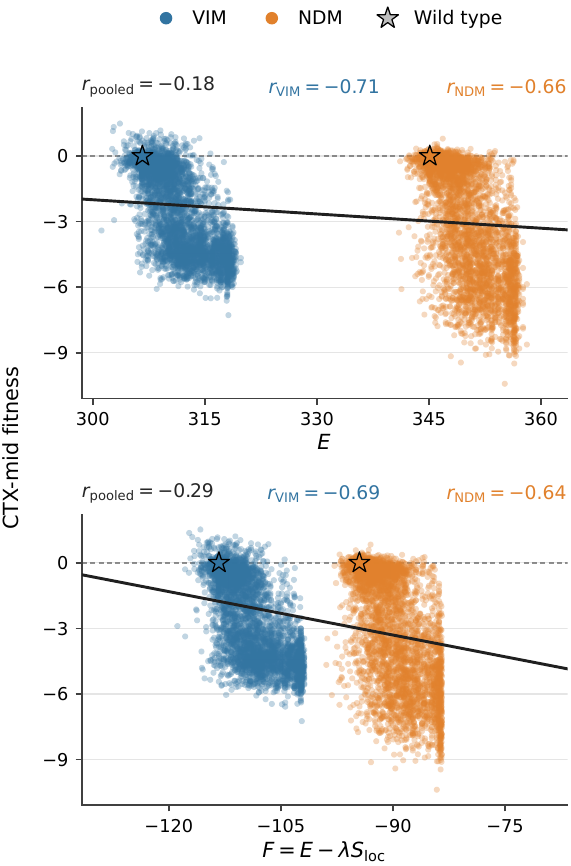}
  \caption{%
    \textbf{Experimental fitness versus sequence-energy scores.}
    Each point is a single amino-acid substitution in VIM-2 (blue) or
    NDM-1 (orange); stars mark the respective wild types, drawn at their
    energy score and at zero fitness by construction.
    Top: raw energy $E$. Bottom: locally corrected score
    $F = E - \lambda S_{\mathrm{loc}}$. Colored coefficients are
    within-background Pearson correlations; black coefficients and lines
    show pooled trends. Both panels span an identical 65-unit window on
    the horizontal axis, centered independently on each score.%
  }
  \label{fig:experimental-fitness}
\end{figure}

Within each sequence background, experimental fitness correlates strongly and
negatively with the change in energy relative to the corresponding wild type:
substitutions with a larger energetic penalty tend to have lower fitness
(Fig.~\ref{fig:experimental-fitness}). For $E$, the within-background Pearson
correlations are $r_{\mathrm{VIM}} = -0.71$ and $r_{\mathrm{NDM}} = -0.66$.
The same trend is retained after applying the local-sequence correction,
$F = E - \lambda S_{\mathrm{loc}}$ ($r_{\mathrm{VIM}} = -0.69$ and
$r_{\mathrm{NDM}} = -0.64$).

The correction places the two wild-type sequences on a more comparable scale:
their separation decreases from approximately 45 energy units in $E$ to
approximately 20 units in $F$. Nevertheless, the pooled correlation remains
weak ($r_{\mathrm{pooled}} = -0.18$ for $E$ and $-0.29$ for $F$). Thus, as
discussed in the main text, $F$ improves cross-sequence calibration but does
not provide sufficient resolution to compare the effects of individual point
mutations across divergent sequence backgrounds.
We report the medium cefotaxime (CTX-mid) assay because, among the available
selection conditions, it gives the clearest within-background relationship
between experimental fitness and the change in $E$ from the relevant wild
type.

\section{SVHN and the CIFAR-10 DDPM}
\label{app:svhn}

\begin{figure*}[!tp]
    \centering
    \includegraphics[width=\textwidth]{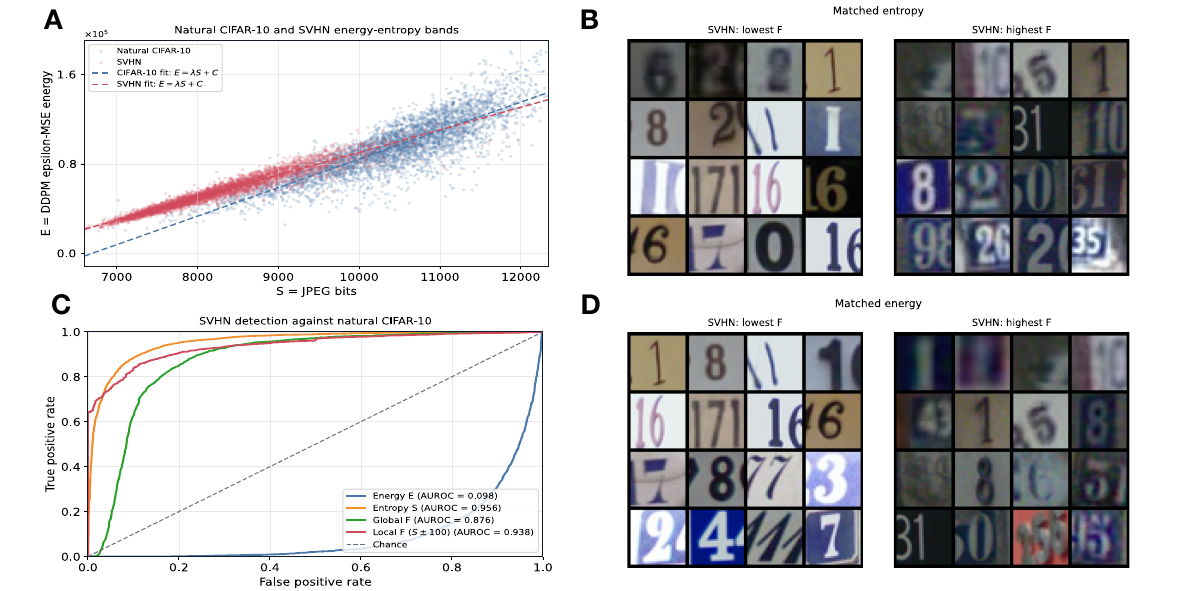}
    \caption{\textbf{Behavior of the CIFAR-10 DDPM scores on SVHN.}
    \textbf{(A)} Energy proxy $E$ against JPEG-compressed size
    $S_{\mathrm{loc}}$ for CIFAR-10 and SVHN, with the fitted band of each
    dataset. SVHN is more compressible and lies at low $S_{\mathrm{loc}}$, but
    sits above the CIFAR-10 band.
    \textbf{(B)} Lowest- and highest-$F$ SVHN images at matched
    $S_{\mathrm{loc}}$.
    \textbf{(C)} ROC curves for separating SVHN from CIFAR-10 using $E$,
    $S_{\mathrm{loc}}$, the globally calibrated $F$, and $F$ against a
    reference set matched to within $\pm100$ bits of $S_{\mathrm{loc}}$. Each
    score is used in its natural direction: low $E$ and low $F$ indicate
    CIFAR-10-like samples, whereas low $S_{\mathrm{loc}}$ indicates SVHN-like
    samples.
    \textbf{(D)} Lowest- and highest-$F$ SVHN images at matched energy.}
    \label{fig:svhn-ood}
\end{figure*}

Although the aim of this work is primarily interpretative, it is worth examining how the proposed quality score behaves on the classic CIFAR-10-versus-SVHN likelihood-scoring problem. SVHN consists of $32\times32$ RGB crops of house-number digits from Google Street View~\cite{svhn}. These images are generally simpler and more compressible than the natural objects in CIFAR-10.

A widely known problem with this benchmark is that models trained on CIFAR-10 often assign very good likelihood scores to SVHN images, sometimes even better than those assigned to many CIFAR-10 training images. This happens even though SVHN is clearly outside the training distribution.

We observe the same behavior with the CIFAR-10 DDPM. We scored $4096$ SVHN test images using the same settings and the value of $\lambda$ fitted on CIFAR-10. SVHN images receive low energy, and raw energy gives an AUROC of only $0.098$ (Fig.~\ref{fig:svhn-ood}A,C). The ordering is therefore almost completely inverted.

The corrected score performs substantially better. The global score
$F(x)=E(x)-\lambda S_{\mathrm{loc}}(x)$ gives an AUROC of $0.876$. When SVHN images are compared with CIFAR-10 images having similar compressed size
($|\Delta S_{\mathrm{loc}}|\leq100$ bits), the AUROC increases to $0.938$. Compressed size alone gives an AUROC of $0.956$, showing that much of the separation between these datasets comes from their different visual complexity. We therefore present this experiment as an interpretation of the score rather than as a new OOD-detection result.

Interestingly, the score remains informative about visual quality within SVHN. At matched $S_{\mathrm{loc}}$ and at matched $E$ (Fig.~\ref{fig:svhn-ood}B) or matched energy (Fig.~\ref{fig:svhn-ood}D), low-$F$ images contain sharper and clearer digits, whereas high-$F$ images are more blurred, cluttered, or ambiguous.

\section{Unbalanced Macrostates in a Gaussian Mixture Model}
\label{app:gmm}

\paragraph{Model.} We use a solvable model in which the macrostates are known exactly: a mixture of five well-separated Gaussian components in $d=10$ dimensions, each with its own covariance scale, so that the components have different entropies. The macrostate of a sample is the component it is most likely to come from, and its exact entropy and reference energy are known.

\paragraph{Imbalance.} The components are given unequal frequencies $\pi_k$, spaced geometrically, so that the most frequent one is $R$ times more frequent than the rarest. We vary $R$ from $1$, where all components are equally frequent and the band of Eq.~\eqref{eq:band} holds exactly, up to $100$. The narrowest component is made the most frequent, so that the frequency term $-\log\pi_k$ and the entropy term shift the band in the same direction, which is the least favourable case for the correction.

\paragraph{Corruptions to detect.} We compare the scores on a detection task of the kind used in the main text. For each setting we draw $4{,}000$ samples from the mixture and build one corrupted counterpart of each of them by adding independent unit-variance Gaussian noise to every coordinate, which pushes a sample away from its component while leaving the component itself unchanged. A useful score should rank these corrupted states above the uncorrupted ones, and we report the AUROC of that separation, pooled over all components.

\paragraph{Scores.} $S_{\mathrm{loc}}$ is the exact context-dependent entropy of the model, $\sum_i h(X_i\mid x_{-i})$, computed from the full mixture by quadrature, and $\lambda$ is fitted by least squares on the uncorrupted samples, as in the main text. We compare $F=E-\lambda S_{\mathrm{loc}}$ with the raw energy and with the exact macrostate-centred score $E-E_{\mathcal{M}(x)}$ of Eq.~\eqref{eq:qrel}, which uses the true component of each sample and is the quantity $F$ is meant to approximate.

\begin{table}[!htbp]
\centering
\footnotesize
\begin{tabular}{@{}ccccc@{}}
\toprule
\shortstack{Imbalance\\$R$} & $\lambda$ & \shortstack{AUROC\\$E$} & \shortstack{AUROC\\$F$} & \shortstack{AUROC\\$E-E_{\mathcal{M}}$}\\
\midrule
1   & $1.00$ & $0.857$ & $0.864$ & $0.864$\\
3   & $1.17$ & $0.874$ & $0.887$ & $0.887$\\
10  & $1.35$ & $0.893$ & $0.910$ & $0.910$\\
30  & $1.50$ & $0.907$ & $0.925$ & $0.925$\\
100 & $1.65$ & $0.920$ & $0.935$ & $0.935$\\
\bottomrule
\end{tabular}
\caption{Gaussian mixture with unbalanced macrostates. $R$ is the ratio between the largest and the smallest component frequency. Means over 3 random seeds and $4{,}000$ samples per setting; the standard deviation across seeds is below $0.008$ for every AUROC.}
\label{tab:gmm-imbalance}
\end{table}

\paragraph{Result.} For equally frequent components the fitted slope is $\lambda=1.00$, the value predicted when the entropy proxy is exact and measured in the units of $E$. As the imbalance grows, the band absorbs part of the frequency term $-\log\pi_k$, which here varies together with the entropy, and the fitted slope increases accordingly. The detection performance is nevertheless unaffected: at every level of imbalance $F$ separates corrupted from uncorrupted samples as well as the exact macrostate-centred score, and better than the raw energy (Table~\ref{tab:gmm-imbalance}). In this model, unbalanced frequencies therefore change the calibration of the band without degrading the corrected score.

\section{TinyLlama under Ancestral Sampling}
\label{app:text-ancestral}

\begin{table*}[!tp]
\centering
\footnotesize
\setlength{\tabcolsep}{3pt}
\begin{tabular*}{\textwidth}{@{\extracolsep{\fill}}llcccccccc@{}}
\toprule
Sampling & Prompts & $n$ & \shortstack{$\lambda$\\(pooled)} & $r$ & \shortstack{$\lambda$\\(prompt means)} & \shortstack{$r$\\(prompt means)} & \shortstack{mean\\$E-S_{\mathrm{loc}}$} & \shortstack{IDR ratio\\(fitted $\lambda$)} & \shortstack{IDR ratio\\($\lambda=1$)}\\
\midrule
Ancestral & 60 & 3150 & $1.10$ $[1.08,1.12]$ & $0.95$ & $1.01$ & $0.998$ & $0.00$ & $0.29$ & $0.30$\\
Ancestral & 3 (main text) & 300 & $1.12$ $[1.09,1.27]$ & $0.94$ & $0.93$ & $0.999$ & $0.00$ & $0.29$ & $0.29$\\
Truncated & 60 & 3150 & $0.79$ $[0.77,0.80]$ & $0.93$ & $0.75$ & $0.995$ & $-0.42$ & $0.27$ & $0.39$\\
Truncated & 3 (main text) & 300 & $0.82$ $[0.80,0.99]$ & $0.93$ & $0.74$ & $1.000$ & $-0.39$ & $0.24$ & $0.34$\\
\bottomrule
\end{tabular*}
\caption{Energy--entropy band of TinyLlama continuations under ancestral and truncated (top-$k=50$, top-$p=0.95$) sampling. Pooled slope with 95\% confidence interval from a bootstrap over prompts; prompt-mean slope from a fit to the mean $(S_{\mathrm{loc}},E)$ of each prompt. IDR ratio: $\operatorname{IDR}(F)/\operatorname{IDR}(E)$ with $\lambda$ fitted or fixed to $1$.}
\label{tab:text-ancestral}
\end{table*}

\begin{table*}[!tp]
\centering
\scriptsize
\setlength{\tabcolsep}{4pt}
\renewcommand{\arraystretch}{1.05}
\begin{tabular}{@{}r>{\raggedright\arraybackslash}p{0.31\textwidth}>{\raggedright\arraybackslash}p{0.27\textwidth}>{\raggedright\arraybackslash}p{0.27\textwidth}@{}}
\toprule
 & Low entropy & Medium entropy & High entropy\\
\midrule
1 & The months of the year are:$^{*}$ & The Pythagorean theorem implies that$^{*}$ & In a distant future$^{*}$\\
2 & The days of the week are Monday, Tuesday, & Photosynthesis is the process by which & Once upon a time\\
3 & The alphabet goes A, B, C, D, & The main cause of the seasons on Earth is & She opened the door and saw\\
4 & Counting from one to twenty: one, two, three, & In economics, inflation refers to & The old man looked at the sea and\\
5 & The planets of the solar system, in order from the Sun, are & A neural network is trained by & I never told anyone this, but\\
6 & The first ten prime numbers are & The French Revolution began in 1789 because & It was a dark and stormy night\\
7 & The capital of France is Paris. The capital of Germany is & DNA replication is important because & My favorite thing about summer is\\
8 & \texttt{def fibonacci(n):} & The theory of evolution by natural selection states that & The letter arrived on a Tuesday morning\\
9 & The chemical symbol for gold is & To bake a loaf of bread, you first need to & If I could travel anywhere, I would\\
10 & The colors of the rainbow are red, orange, & The difference between weather and climate is that & The city was quiet when\\
11 & The four seasons of the year are & Vaccines work by & He picked up the phone and said\\
12 & Water boils at 100 degrees Celsius and freezes at & The speed of light in vacuum is & Dear diary, today\\
13 & The continents of the world are & A good way to improve your sleep is to & The robot woke up and\\
14 & \texttt{for (int i = 0; i < n; i++) \{} & The stock market is & Nobody expected the meeting to\\
15 & The Roman numerals for 1 to 10 are I, II, III, & Climate change affects agriculture by & Under the bridge there was\\
16 & The square numbers are 1, 4, 9, 16, & The human heart has four chambers, which & The best advice I ever received was\\
17 & The first President of the United States was & Recursion in computer science means & When the music stopped,\\
18 & The noble gases are helium, neon, & The Industrial Revolution changed society because & Somewhere in the forest,\\
19 & The US states that border Canada include & Antibiotics should not be used against viruses because & The painting on the wall\\
20 & Twinkle, twinkle, little star, & The main function of the kidneys is & Yesterday I\\
\bottomrule
\end{tabular}
\caption{The 60 TinyLlama prompts used under ancestral sampling, grouped by the response entropy they were designed to induce. Asterisks mark the three prompts of the main text.}
\label{tab:text-prompts}
\end{table*}

Under untruncated (ancestral) sampling, the expected surprisal of each token equals the entropy of the predictive distribution it is drawn from, so next-token entropy is an exact local-entropy proxy in the units of $E$ and the band should have unit slope. To test this, and to check that the band is not specific to the three prompts of the main text, we generated continuations for 60 prompts designed to induce low, medium and high response entropy (20 each, including the three of the main text; Table~\ref{tab:text-prompts}), with ancestral sampling at temperature $1$: 100 continuations for each original prompt and 50 for each of the others ($3{,}150$ in total), scoring the exact sampled tokens. The truncated sampler of the main text was rerun on the same prompts.

\begin{figure}[!htbp]
    \centering
    \includegraphics[width=\columnwidth]{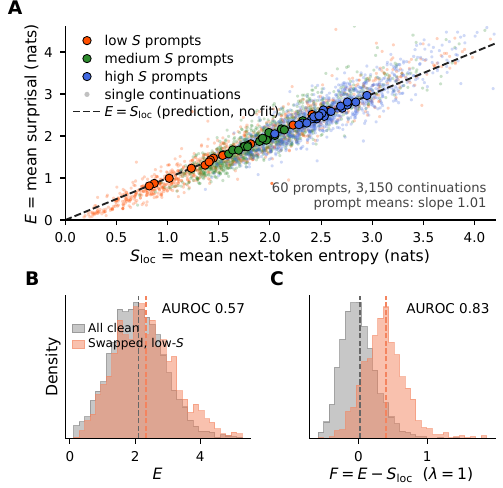}
    \caption{TinyLlama under ancestral sampling, 60 prompts. \textbf{(A)} Single continuations (small dots) and prompt means (large dots), coloured by prompt entropy; the dashed line is the parameter-free prediction $E=S_{\mathrm{loc}}$. \textbf{(B,C)} Distributions of $E$ and $F=E-S_{\mathrm{loc}}$ ($\lambda=1$, not fitted) for all uncorrupted continuations and for two-word-swapped continuations of the low-entropy prompts; dashed lines mark the means.}
    \label{fig:text-ancestral}
\end{figure}

Under ancestral sampling the mean of $E-S_{\mathrm{loc}}$ is $0.001$ nats and the prompt means lie on $E=S_{\mathrm{loc}}$ with slope $1.01$, intercept $-0.02$ and $r=0.998$, without any fitting (Fig.~\ref{fig:text-ancestral}A, Table~\ref{tab:text-ancestral}). Fixing $\lambda=1$ in advance reduces the spread of $F$ almost as much as the fitted slope and removes $93\%$ of the spread of prompt-mean energies.

\section{Chorismate-Mutase Designs}
\label{app:cm}

\paragraph{Data and scoring.} We use the $2{,}684$ chorismate-mutase designs assayed for enzymatic activity in vivo by \citet{netti2026expanding}, generated with four DCA-type models (bmDCA, eaDCA, edDCA and meDCA) and targeted to $20$--$25\%$, $40$--$45\%$ and $60$--$65\%$ divergence from natural sequences, and labelled by the functional classification provided with the data; $367$ of them are active. These designs all share one experimental classification, which is why we use them rather than the earlier library of \citet{russ2020evolution}. All sequences keep their original alignment of $L=96$ columns and $q=21$ states, including gaps, and are scored with the same bmDCA Potts model of natural sequences: $E$ is the Potts Hamiltonian without the normalization constant and $S_{\mathrm{loc}}$ the CDE summed over positions, in nats. The band is fitted by least squares on the $1{,}258$ natural sequences, without sequence weights and without activity labels, giving $\lambda=1.06$ and $r=0.91$.

\begin{figure}[!htbp]
    \centering
    \includegraphics[width=\columnwidth]{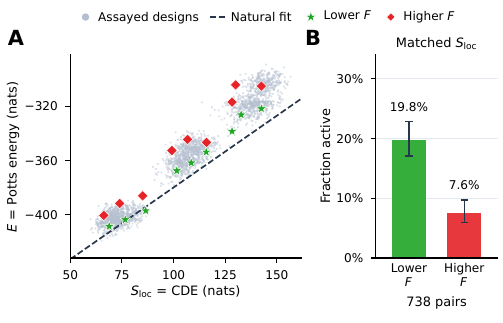}
    \caption{Activity of designed chorismate mutases at matched local entropy, as in Fig.~\ref{fig:cm}. \textbf{(A)} Lower- and higher-$F$ members of representative pairs matched in $S_{\mathrm{loc}}$, selected as in Fig.~\ref{fig:cm}; at fixed $S_{\mathrm{loc}}$, a lower $F$ means a lower energy. \textbf{(B)} Fraction of active designs over all $738$ matched pairs (95\% Wilson intervals).}
    \label{fig:cm-matchedS}
\end{figure}

\paragraph{Matched comparisons.} Within each stratum of generating model and target divergence, designs are divided into six quantile bins of the matching variable ($S_{\mathrm{loc}}$ or $E$); in each bin, the bottom and top thirds of $F$ are matched one to one by minimizing the difference in that variable, with a maximum of $0.1$ standard deviations. Every design is used at most once and activity is never consulted. This gives $771$ pairs at matched $E$, where lower-$F$ designs are active in $25.6\%$ of cases against $4.3\%$ for higher-$F$ designs (difference $21.3$ percentage points, 95\% CI $[18.0,24.5]$ from a bootstrap over pairs; Fig.~\ref{fig:cm}), and $738$ pairs at matched $S_{\mathrm{loc}}$, with $19.8\%$ against $7.6\%$ ($12.2$ points, $[9.1,15.4]$; Fig.~\ref{fig:cm-matchedS}). Both differences are significant (exact McNemar test, Holm-corrected $p<10^{-12}$). At matched $S_{\mathrm{loc}}$ a lower $F$ is simply a lower energy, so that comparison tests the energy at fixed complexity; the matched-energy comparison of the main text instead isolates the entropy term, and shows that it carries information about function that the energy alone does not.

Because the tails are taken within each stratum and bin, the lower-$F$ member of a pair is not necessarily of low $F$ compared with all designs of similar complexity. Keeping only the pairs whose members lie in the bottom, respectively top, third of $F$ among all designs within $\pm5$ nats of the matched coordinate strengthens the effect, to $26.9\%$ against $4.1\%$ at matched $E$ ($565$ pairs) and $24.8\%$ against $5.2\%$ at matched $S_{\mathrm{loc}}$ ($270$ pairs). The pairs drawn in Figs.~\ref{fig:cm} and~\ref{fig:cm-matchedS} are taken from this restricted set.

\paragraph{Global ranking.} The AUROC of Table~\ref{tab:cm-auroc} uses the same $2{,}684$ designs, with lower scores predicting activity. Its rows group the designs by the divergence they were targeted to; the reported distance is the Hamming distance of a design to the closest natural sequence over the $96$ alignment columns.

\end{document}